\documentclass[sigconf%,authordraft,review
]{acmart}
\usepackage{subcaption}
\usepackage{enumitem}
\usepackage{hyperref}
\usepackage{cleveref}
\usepackage{array}
\usepackage{balance}
\usepackage{mathtools}
\usepackage[font=small]{caption}
\usepackage{tikz}             % also loads xcolor, which provides \definecolor
\usetikzlibrary{arrows.meta,calc,shadows}
\usepackage{amsmath}          % for \boldsymbol (acmart already loads it)
\usepackage{textcomp}
\usepackage{pgfplots}
\pgfplotsset{compat=1.18}
\usepgfplotslibrary{groupplots}
\AtBeginDocument{%
  }

\setcopyright{acmlicensed}
\copyrightyear{2018}
\acmYear{2018}
\acmDOI{XXXXXXX.XXXXXXX}
\acmConference[Conference acronym 'XX]{Make sure to enter the correct
  conference title from your rights confirmation email}{June 03--05,
  2018}{Woodstock, NY}
\acmISBN{978-1-4503-XXXX-X/2018/06}

\begin{document}

\newcommand{\bem}[1]{{\bf\em #1}}
\newcommand{\dfix}[1]{\textcolor{black}{#1}}
\newcommand{\dpal}[2][]{#1\frombody{blue}{DP}{#2}}
\newcommand{\rreva}[2][]{#1\frombody{red}{RR}{#2}}
\newcommand{\stq}[2][]{#1\frombody{green}{STQ}{#2}}
\newcommand{\ar}[2][]{#1\frombody{brown}{Adam}{#2}}
\newcommand{\assign}[2][]{#1\frombody{magenta}{Assigned To}{#2}}
\newcommand{\addt}[1]{\textcolor{mycolor1}{#1}}
\newcommand{\removet}[1]{\textcolor{red}{#1}}
\newcommand{\fixme}[1]{\textcolor{red}{\bf FIXME: #1}}

\newcommand{\grcs}{\mbox{{\scshape Grcs}}}

\newtheorem{mydef}{\bf Definition}
\crefname{mydef}{Definition}{Definitions}
\Crefname{mydef}{Definition}{Definitions}

\newcommand{\frombody}[3]{
\noindent
\textcolor{#1}{
{$\bf [\!\![\!\![$}\underline{{\bf #2}}
{\bf :}
{\em #3}{$\bf ]\!\!]\!\!]$}}
{}}

\newcommand{\eg}{\mbox{{\em e.g.}}}
\newcommand{\ie}{\mbox{{\em i.e.}}}
\newcommand{\cf}{\mbox{{c.f.}}}
\newcommand{\viz}{\mbox{{\em viz.}}}
\newcommand{\etal}{\mbox{{\em et.al.}}}
\newcommand{\B}{$\bullet$}
\newcommand{\wrt}{\emph{wrt}}

\newcommand{\weight}{Weight}
\newcommand{\alphaj}{$\alpha$-j }
\newcommand{\eptfull}{Expected Processing Time}
\newcommand{\eptabbr}{EPT}
\newcommand{\quantint}[1]{INT~#1}
\newcommand{\quantfp}[1]{FP~#1}
\newcommand{\quantmixed}{Mixed}
\newcommand{\logicjob}{Logic Intensive Job}
\newcommand{\datajob}{Data Intensive Job}
\newcommand{\mixedjob}{Mixed Job}
\newcommand{\virtualschedule}{Virtual Schedule}

\newcommand{\pname}{\mbox{{\scshape Sharp}}} %GraphEVAL
% \newcolumntype{C}[1]{>{\centering\arraybackslash}p{#1}}
% \newcolumntype{L}[1]{>{\arraybackslash}p{#1}}

\newcolumntype{C}[1]{>{\centering\arraybackslash}p{#1}}
\newcolumntype{L}[1]{>{\arraybackslash}p{#1}}
\newcommand{\pmodel}{point model}
\newcommand{\dmodel}{dendritic model}

\newcommand*{\blackcircled}[1]{%
  \tikz[baseline=(char.base)]{%
    \node[shape=circle, fill=black, text=white, inner sep=0.5pt] (char) {#1};%
  }%
}

\title{$\pname$: Sparse Hardware for Accurate Recurrent Processing}
\author{Riccardo Revalor, Adam H. Ross, Jalees Rehman, Debjit Pal}
\email{\{rreva, aross50, jalees, dpal2\}@uic.edu}
% \correspondingauthor
\affiliation{%
  \institution{University of Illinois Chicago}
  \city{Chicago}
  \state{Illinois}
  \country{USA}
}

% \affiliation{%

% \affiliation{%

% \affiliation{%

% \affiliation{%

% \affiliation{%

% \affiliation{%

% \correspondingauthor
% \affiliation{%

\renewcommand{\shortauthors}{Revalor et al.}
\begin{abstract}
%\rreva{UPDATE!}
Spiking neural networks (SNNs) promise energy-efficient inference, since silent neurons trigger no synaptic computation. On Graphics Processing Units (GPUs), however, every neuron in an SNN is updated at every step. Most SNNs use point neurons, which sum all inputs into one membrane
potential. Dendritic neurons split their inputs among branches with their own
time constants. %Dendritic neurons 
They improve accuracy on temporal tasks but add state to every neuron, and, to our knowledge, no FPGA accelerator supports them in recurrent SNNs. We present $\pname$, an event-driven FPGA accelerator for recurrent SNNs with dendritic neurons. %Since each input connects to exactly one branch of each neuron, a spike costs one multiply-accumulate (MAC) per neuron, regardless of the branch count. Built from verified hardware primitives, $\pname$ reproduces an {\tt FP32} software reference bit-exactly. On an AMD Alveo U55C, it is {\em up to} 174$\times$ faster than a GPU at batch size 1 (SHD, SSC, TIMIT) and consumes {\em up to} 7.9$\times$ less energy than a GPU at batch size 64 (SSC, SHD). On SHD, eight-branch neurons cost 1.5$\times$ the latency of point neurons and reach 86.4\% accuracy, above every point-neuron network we evaluated.
In \pname{}, a spike costs one multiply-accumulate
per neuron for any number of branches. Its formally verified primitives make it
bit-exact with an {\tt FP32} reference. On an AMD
Alveo U55C, %it has up to 142$\times$ higher throughput and 448$\times$ less
%energy than a GPU at batch 1, and up to 10.3$\times$ and 19.4$\times$ at batch
%64.
it has up to 19$\times$ higher throughput and 45$\times$ less energy than a compiled GPU at batch 1, and up to 1.9$\times$ and 4.3$\times$ at batch 64.
Dendrites add 15.1 accuracy points on average, which wider point
models do not reach. %\rreva{put CCS, keywords}.
\end{abstract}



\received{20 February 2007}
\received[revised]{12 March 2009}
\received[accepted]{5 June 2009}


\maketitle

\section{Introduction}\label{sec:introduction}

Artificial Neural Networks (ANNs) are widely used to  recognize speech and images and
translate text~\cite{lecun2015deep}, %a fundamental disparity remains between the artificial, point-neuron abstractions of current neuronal models and the complex dynamics of biological neuronal networks \cite{hassabis2017neuroscience,Pircher2021structure}.
but %they usually require 
at %an energy cost far above 
their energy demands far exceeds
that of the biological brain %, from which they take inspiration
which inspired them~\cite{mcculloch1943logical}, %and consumes only  %. A single data-center GPU is rated at up to 700\,W~\cite{nvidia2023h100}, far higher than the 
which usually operates at $\approx$20\,W~\cite{balasubramanian2021brain}. %consumed 
%used by the %biological 
%brain 
%A part of the brain's efficiency is because communication between neurons is kept sparse, as 
Much of this efficiency comes from sparse communication among different brain regions. In the cortex, communication %costs 
costs $\approx$35
times more energy than computation~\cite{levy2021communication} and
%the energy budget allows fewer than 1\% of cortical neurons to be
fewer than 1\% of neurons are
%strongly 
active at any time~\cite{lennie2003cost}.
%ANNs have two main limitations with respect to biological neuronal circuits. First, this sparsity is not always enforced, because in a standard forward pass every neuron is evaluated and every activation is propagated to the next layer through dense matrix multiplications. Second, They resort to 
%Biological neurons
%perform many heterogeneous computations: their dendrites independently integrate
%different inputs, each with its own time modality, before the
%soma decides whether to
%release a discrete spike or not~\cite{london2005dendritic,poirazi2003pyramidal}.
Spiking Neural Networks (SNNs) %partially implement these dynamics in 
bring this sparsity to the computational world~\cite{maass1997networks}. A spiking neuron
integrates its inputs into a membrane potential and 
emits a spike only
when its membrane potential crosses a threshold. Most neurons are therefore
silent most of the time, \ie, do not produce any spike, and in principle a silent neuron has a zero energy cost~\cite{roy2019towards}. %equal to zero 

\textbf{However, there are still two main challenges}. \emph{First}, the majority of SNNs use neurons that cannot modulate different input modalities at once and do not have %yet 
richer temporal dynamics typical of biological neurons, such as adaptive thresholds, heterogeneous time
constants or dendritic branches (we call these \emph{point neurons}). We believe point neurons can limit %their 
SNNs' accuracy on heterogeneous, temporal tasks, such as speech recognition. \emph{Second}, their efficiency is limited by the hardware in which these models are deployed, which is usually GPU~\cite{sjelly2023fang, Yavuz2016}. %\rreva{(cite GPU SNN frameworks, e.g.\ SpikingJelly (Fang et al., Sci.\ Adv.\ 2023) and GeNN (Yavuz et al., Sci.\ Rep.\ 2016)}. 
SNNs evolve in discrete steps which must be processed one after another, because each step depends on the previous one through the
membrane potentials and, if the SNN is recurrent, also through the spikes~\cite{eshraghian10242251}. The {\em key problem} is that %, since 
the GPU runs each operation as a separate kernel, starting each kernel and waiting for it to finish results in fixed costs %, paid 
at every timestep, thereby %which can 
slowing down the overall execution~\cite{pytorch2}. %running time 
We can process multiple inputs in parallel to amortize this cost, but they need to be available at the same time. However, it won't shorten the processing of individual inputs. %, and we are not shortening their processing. 
%While inferencing, a GPU does not discriminate between a zero or a non-zero input and regardless multiplies it with corresponding element of the weight matrix. Therefore, A silent neuron still incurs the full computational overhead as if it was active, resulting in little energy saving. 
During GPU inference, layers are computed as dense matrix multiplications, so zero and non-zero activations are multiplied by their weights alike \cite{han2016eie,yik2025neurobench}. A silent neuron therefore costs as many operations as an active one, and little energy is saved; Müller-Cleve et al. found that SNN power on a Jetson GPU varied by less than 1\% across input sparsity~\cite{mullercleve2022braille}. %levels \cite{mullercleve2022braille}.

% In every case, each step updates every neuron, whether or not a spike has arrived, so the silence of most
% neurons saves little energy.

Two categories of prior research %lines of work 
address these limits. %, each taking on one of them. 
The first uses more brain-inspired neurons to increase
accuracy in classification~\cite{bellec2018lsnn,perez2021heterogeneity,zheng2024dhsnn}.
The second moves SNNs to dedicated hardware to perform computation %work 
only when a spike
arrives, such as neuromorphic chips~\cite{intel2021loihi2,scholze2026spinnaker2}
and FPGA-based SNN accelerators~\cite{szczerek2026quarter,karamimanesh2025survey}.

\bem{We argue that neither category, %line, 
on its own, %is 
is enough to make SNNs both accurate and efficient}. Richer, more brain-inspired neurons can raise accuracy ($\eg$, %giving 
brain-inspired time constants to neurons raises the accuracy of a recurrent SNN of 128 neurons from 71.7\% to 82.7\% on the SHD %speech 
%benchmark, 
and from 49.7\% to 56.6\% on SSC~\cite{perez2021heterogeneity}), %but they require more computation, because they %may 
%carry additional state variables to model new dynamics, and each of these variables is updated at every time step. 
but they require more computation as %, because 
they require %carry 
additional state variables to model new dynamics~\cite{yin2021srnn}. %, and each of these variables is updated at every time step ($\eg$, an adaptive LIF neuron costs three multiply-accumulates (MAC) per step instead of one~\cite{yin2021srnn}).
Dedicated hardware alone can lower the energy footprint because it is optimized %for the exact family of networks deployed on it 
for SNNs ($\eg$, the Loihi %neuromorphic chip 
runs a keyword spotter with $110\times$ less energy per inference than a GPU at equal accuracy~\cite{blouw2019benchmarking}).  %and, among other perks, can perform work 
%Such hardware only compute when a spike arrives, so silent inputs are not processed. %But dedicated hardware cannot improve accuracy. 
However, dedicated hardware does not change accuracy, which is set by the model it runs. %Moreover, if it accelerates SNNs based on point neurons, 
If the model uses point neurons, accuracy is typically raised by adding more neurons, and on such hardware each added neuron costs memory, time, energy, %The first line therefore makes SNNs more accurate but more expensive, and the second makes them less expensive but cannot improve accuracy.
and physical resources. %($\eg$, silicon area in ASICs or logic utilization in FPGAs).

To address these challenges, we study both categories %lines 
and %try to find the best trade-off 
measure the trade-off between them. We %create a set of novel SNN architectures on FPGA 
design brain-inspired SNN models and accelerate them using custom FPGA-based accelerators %of our own 
and %tailor 
apply them to %address speech classification, 
speech recognition, %which is a very heterogeneous and temporal task, 
a task that spans different time scales and is suitable for brain-inspired neurons~\cite{perez2021heterogeneity}. 

%We address three research questions:
%We address three research questions, one for each line and one for their combination:
\textbf{Our vision, therefore, is that SNNs should inherit two principles of the brain together: richer, brain-inspired neurons and computation only where spikes occur. % so that a 
This way, a custom FPGA accelerator can %run 
execute them more accurately than point-neuron SNNs and with lower latency and energy than a GPU.}
Achieving this vision requires exploration and %an
effective solutions to the following three research questions (RQs):

\begin{enumerate}[label=\textbf{RQ\arabic*}: , leftmargin=*, parsep=0cm, itemindent=2.7em, 
itemsep=0.0em, topsep=0.1em]
    \item %Can the dynamics of richer, brain-inspired neurons be mapped to FPGA hardware exactly, with building blocks that can be reused across different neuronal models?
    Can a library of FPGA building blocks implement both point and richer, brain-inspired dendritic neurons, reproducing their software models bit for bit?
    %\item How much energy can the hardware save for recurrent SNNs, first by skipping silent inputs and then by reducing numerical precision, and at what cost in accuracy?
    \item %How much faster and more energy-efficient than a GPU can an
    %FPGA run recurrent SNNs, by skipping silent inputs and by reducing
    %numerical precision, and at what cost in accuracy?
    %How much faster and more energy-efficient an SNN running on a GPU can be compared to the same SNN running on an FPGA, especially for recurrent SNNs,  by skipping silent inputs? %and by reducing
    %numerical precision, and at what cost in accuracy?
    %How much faster and more energy-efficient can the same recurrent SNN run on an FPGA than on a GPU, if the FPGA is event-driven, processing only the inputs that carry a spike?
    How much faster and more energy-efficient is an event-driven FPGA accelerator, which processes only the inputs that carry a spike, on a %the same 
    recurrent SNN than a GPU?
    \item Does combining richer neurons with event-driven %hardware 
    FPGA accelerators yield a better trade-off between accuracy and energy than either line alone?
\end{enumerate}

To answer these RQs, we make the following key contributions:

\begin{itemize}[leftmargin=*, parsep=0cm, itemindent=0em, itemsep=0.0em, topsep=0.1em]

\item \textbf{A library of formally verified FPGA primitives that is exact in \texttt{FP32}.} %We build both the \pmodel{} and the \dmodel{} from nine parameterized primitives, and we {\em formally} prove each one equivalent to the \texttt{FP32} ordered reference. Every accelerator we build from them reproduces the reference bit for bit on the complete SHD, SSC, and TIMIT benchmarks data %test 
%sets.
We build both the \pmodel{} and the \dmodel{} from nine parameterized primitives. We {\em formally} prove each primitive equivalent to the \texttt{FP32} ordered reference. Every accelerator we build from them reproduces the reference bit for bit on the complete SHD, SSC, and TIMIT test sets.

%\item \textbf{\pname{}, to our knowledge, the first FPGA-based accelerator for recurrent SNNs with dendritic neurons.} We process only the inputs that carry a spike, and each spike costs one multiply-accumulate (MAC) per neuron for any number of branches. On an AMD Alveo U55C, \pname{} has {\em up to} 142$\times$ (geomean: 81$\times$) higher throughput and {\em up to} 448$\times$ (geomean: 254$\times$) less energy per sample than a GPU at batch 1, and {\em up to} 10.3$\times$ (geomean: 4.2$\times$) higher throughput and {\em up to} 19.4$\times$ (geomean: 9.5$\times$) less energy per sample at batch 64.
\item \textbf{\pname{}, to our knowledge, the first FPGA accelerator for recurrent SNNs with dendrites} A spike costs one multiply-accumulate (MAC) per neuron for any number of branches. %On an AMD %Alveo 
%U55C, it has {\em up to} 142$\times$ (geomean: 81$\times$) higher throughput and 448$\times$ (254$\times$) less energy per sample than a GPU at batch 1, and {\em up to} 10.3$\times$ (4.2$\times$) and 19.4$\times$ (9.5$\times$) at batch 64.
On an AMD Alveo U55C, it has {\em up to} 19$\times$ (geomean: 11$\times$) higher throughput and 45$\times$ (32$\times$) less energy per sample than a compiled GPU at batch 1, and {\em up to} 1.9$\times$ (1.1$\times$) and 4.3$\times$ (3.2$\times$) at batch 64.

\item \textbf{Dendrites for accuracy, events for efficiency.} %We show that dendrites raise accuracy by {\em up to} 21.9 percentage points (pp) (avg: 15.1) with at most 11\% more parameters, which wider point models do not reach. Event-driven processing lowers the energy of the \dmodel{} by {\em up to} 88$\times$ (geomean: 31$\times$), and on \pname{}, dendrites cost only {\em up to} 2.0$\times$ (geomean: 1.8$\times$) the energy of point neurons, against 4.1$\times$ (geomean: 3.3$\times$) on the frame-based accelerator. The \dmodel{} on \pname{} is therefore more accurate than the \pmodel{} on the frame-based accelerator, at {\em up to} 22$\times$ (geomean: 9.2$\times$) less energy.
Dendrites raise accuracy by {\em up to} 21.9 pp (avg. 15.1) with at most
11\% more parameters than \pmodel{}. %parameters, which wider point models do not reach. 
On \pname{} they cost
%at most 
{\em up to}
2.0$\times$ the energy of point neurons, against 4.1$\times$ on the frame-based
accelerator. The \dmodel{} on \pname{} is more accurate than the \pmodel{} on the frame-based accelerator at {\em up to} 22$\times$ less energy.
\end{itemize}

%RESULTS TABLE TO PUT IN RESULTS SECTION
%\input{tables/snn_fpga_comparison_SHD}
%\input{tables/snn_fpga_comparison_SSC}
%\input{tables/table_works_highlevel}
%\input{tables/ssc_shd_internal_comparison}
\section{Background
%\dpal{START}
}\label{sec:background}

\begin{figure}
    \centering
    \includegraphics[width=0.9\columnwidth]
    {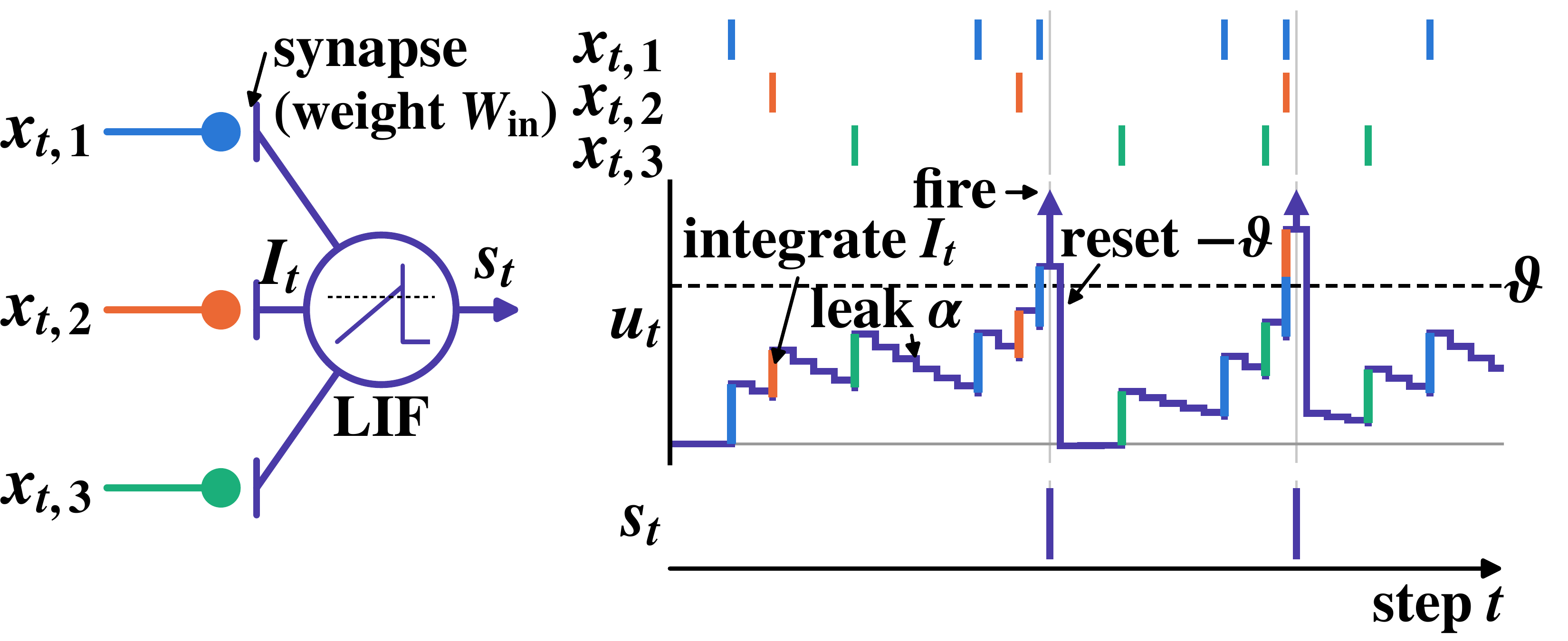} 
    \vspace{-4mm}
    %\caption{Leaky integrate-and-fire (LIF) neuron. \textit{Left:} input spikes $x_i$ reach the neuron through synapses, each scaling them by a weight $w_i$. \textit{Right:} each weighted input spike raises the membrane potential $U(t)$ (step colored by its input, height $w_i$), which otherwise leaks toward rest; when $U(t)$ crosses the threshold $\theta$, the neuron fires an output spike $S(t)$ and resets.}
    \caption{LIF neuron. Left: synapses scale the input spikes $x_i$ by
weights $w_i$. Right: each weighted spike raises $u_t$, which otherwise leaks; when
$u_t$ crosses the threshold, the neuron emits $s_t$ and resets.}\label{fig:background_lif}
    \vspace{-5.5mm}
\end{figure}

\noindent \textbf{Spiking Neural Networks (SNNs)}.
Inspired by neuroscience, 
SNNs communicate via discrete and asynchronous spikes rather than continuous signals~\cite{wang2025theoretical}. %Their %nucleus 
SNN's %atomic 
compute element (CE) is the {\em spiking neuron}, which emits a spike when its membrane potential crosses a threshold~\cite{maass1997networks}. Among %many 
spiking neuronal models, the leaky integrate-and-fire (LIF) is widely used (\Cref{fig:background_lif}), with dynamics described as follow~\cite{LAPICQUE_1907,GERSTNER_KISTLER_2002}: %and is described by the following recurrence equation
%\begin{align}
%  u_t &= \alpha\, u_{t-1} + I_t - \vartheta\, s_{t-1}, \label{eq:lif}\\
%  s_t &= \Theta\!\left(u_t - \vartheta\right), \label{eq:spike}
%\end{align}
$u_t = \alpha\, u_{t-1} + I_t - \vartheta\, s_{t-1}$ and $s_t = \Theta\!\left(u_t - \vartheta\right)$,
where $u_t$ is the membrane potential at step $t$, $I_t$ the input
current to the neuron, $\alpha \in (0,1)$ the leaky factor, %set by the membrane time
%constant, 
$\Theta$ is the spike function (\eg, Heaviside step
function \cite{neftci2019surrogate}), and $\vartheta$ is the spiking threshold, which also resets the potential by subtraction~\cite{neftci2019surrogate,eshraghian10242251}.
Since the neuron sums all its inputs into a single potential, we refer
to it as a \emph{point neuron}. In recurrent SNNs, at each layer we combine the %the 
input to %of 
the
layer, $\vec{x_t}$, with the spikes the layer emitted at the previous temporal step: $I_t = W_{\mathrm{in}}\, \vec{x_t} + W_{\mathrm{rec}}\, \vec{s_{t-1}} + b$, where $\vec{x_t}$ holds one entry per input \emph{channel}, which is a source of input spikes~\cite{cramer2022heidelberg}. % such as one 
%\eg, one frequency band of an artificial cochlea~\cite{cramer2022heidelberg}. 
A \emph{synapse} connects one input, an input channel or a neuron of the layer, to a neuron, and carries a learned weight ($\eg$, an entry of $W_{\mathrm{in}}$ in \Cref{fig:background_lif}), that scales every spike passing through it (\Cref{fig:background_lif}). Researchers have used recurrent SNNs for temporal tasks such as speech and video recognition~\cite{bellec2018lsnn,yin2021srnn}
%probably better in methodology to substantiate our kernel
Most entries of $\vec{x_t}$ and $\vec{s_{t-1}}$ are zero ({\bf 0}), \ie, sparse vector, because spiking
inputs usually activate only a few channels per step~\cite{cramer2022heidelberg}. %and
%neurons tend to be silent at most steps. %$I_t$ can therefore be
%computed in two ways: a frame-based evaluation multiplies the full
%matrices at every step, whereas an event-driven evaluation adds only
%the columns of $W_{\mathrm{in}}$ and $W_{\mathrm{rec}}$ that correspond
%to non-zero entries, so its work grows with the number of input events
%and spikes~\cite{dampfhoffer2023snns}.
%Thus, we can compute $I_t$ either %through 
%with a frame-based approach, multiplying the full $W_{\mathrm{in}}$ and $W_{\mathrm{rec}}$ at every step, or with a an event-driven approach, adding only columns of the matrices that have non-zero entries, thus its work grows with the number of input events and
%spikes~\cite{dampfhoffer2023snns}.

\smallskip

\noindent \textbf{SNNs from GPU Training to FPGA Inference}
%The training of SNNs has the goal of adjusting the %synaptic 
%weights of the neurons, along with their %relative 
%spiking threshold ($\eg$, $\vartheta$) and time constants ($\eg$, $\alpha$). The Back-Propagation Through Time (BPTT) algorithm is the common choice %of training algorithm
%for training~\cite{neftci2019surrogate, LILLICRAP201982}. BPTT, %which 
%and 
%unrolls the network over its time steps and propagates
%gradients through the unrolled graph. If one %we 
%uses the Heaviside function as $\Theta$, its derivative will be undefined at %the threshold 
%$\vartheta$, so no gradient can pass through a spike. To solve this vanishing derivative problem,  %issue, 
%Surrogate-Gradient Training (SGT) keeps $\Theta$ in the forward pass but replaces its
%derivative in the backward pass with a smooth function (\eg, ) that peaks at
%the threshold
%$\vartheta$~\cite{neftci2019surrogate}. 
Training of SNNs adjusts the weights of the neurons, their thresholds ($\eg$, $\vartheta$), and their time constants ($\eg$, $\alpha$). The common training algorithm is Back-Propagation Through Time (BPTT)~\cite{neftci2019surrogate, LILLICRAP201982}. BPTT unrolls the network over its time steps and propagates gradients through the unrolled graph. With the Heaviside function as $\Theta$, the derivative is zero everywhere except at $\vartheta$, where it is undefined. No gradient can therefore pass through a spike. Surrogate-Gradient Training (SGT) keeps $\Theta$ in the forward pass. In the backward pass, it replaces the derivative of $\Theta$ with a smooth function that peaks at $\vartheta$~\cite{neftci2019surrogate}.
Training %of SNNs 
is usually performed on a GPU, so that SGT can reuse the automatic differentiation of deep-learning
frameworks and processes large batches of training samples in
parallel~\cite{eshraghian10242251,fang2023spikingjelly}. After training, the parameters of an SNN are fixed, enabling %thus 
inference %can
%run 
on dedicated hardware such as FPGAs~\cite{karamimanesh2025survey}.
Most FPGA accelerators, especially the ones \emph{at the edge}~\cite{amdpynq}, %(\rreva{PYNQ ref?}), 
represent weights and neuron states with fixed point precision, %thus there can be a 
resulting in a mismatch between the FPGA inference results and the software model~\cite{umuroglu2017finn,karamimanesh2025survey}. %Floating point precision does not guarantee identical results either, since floating point addition is not associative, therefore it requires to match the exact order of terms used by the GPU. -> ALREADY STATED IN METHDOLOGY WHEN EXPLAININ OUR ACCELERATOR

\section{Methodology %Our Approach and Methodology
}\label{sec:approach}

\begin{figure}
  \centering
  \resizebox{0.9\columnwidth}{!}{
  \definecolor{flowStep}{RGB}{0,114,178}% blue: steps, MACs
\definecolor{flowRQ}{RGB}{213,94,0}%    vermillion: challenges and RQs
\definecolor{flowN1a}{RGB}{30,70,200}%  neuron 1, branch 1: royal blue
\definecolor{flowN1b}{RGB}{125,50,175}% neuron 1, branch 2: purple
\definecolor{flowN2a}{RGB}{0,150,70}%   neuron 2, branch 1: green
\definecolor{flowN2b}{RGB}{205,25,105}% neuron 2, branch 2: magenta
\definecolor{flowAcc}{RGB}{40,160,60}%  accuracy scale: green
\definecolor{flowEn}{RGB}{215,48,39}%   energy scale: red
\begin{tikzpicture}[
    x=1cm, y=1cm, font=\fontsize{10}{11}\selectfont\bfseries, text=black,
    line cap=round, line join=round,
    panel/.style={draw=flowStep, fill=none, line width=0.8pt,
                  rounded corners=3pt, minimum width=1.92cm,
                  minimum height=2.98cm, inner sep=0pt},
    num/.style={circle, draw=flowStep, line width=0.9pt, fill=white,
                inner sep=0pt, minimum size=14pt},
    title/.style={align=center, inner sep=0pt, anchor=north},
    tag/.style={rounded corners=4pt, draw=flowRQ, line width=0.8pt,
                fill=flowRQ!14, inner sep=2pt},
    band/.style={rounded corners=3pt, fill=black!9},
    chev/.style={-{Triangle[length=5.5pt,width=9pt]}, line width=3pt,
                 line cap=butt, draw=flowStep},
    on/.style={fill=flowStep!75, draw=white, line width=0.5pt},
    off/.style={fill=white, draw=black!25, line width=0.4pt},
    waste/.style={fill=black!22, draw=white, line width=0.5pt},
    % ---- the running example of Fig. fig:running: 6 inputs (rows:
    %      x1, x2, x3, s1, s2, 0) x 2 neurons (columns); x2 and s1 carry a
    %      spike. #1 = 0 frame-based, 1 SHARP, 2 SHARP with dendrites
    pics/layer/.style={code={
      \def\sh{0.17}\def\sw{0.42}
      \foreach \r in {0,...,5} {
        \pgfmathsetmacro\yy{0.51-(\r+1)*\sh}
        \ifnum\r=1 \def\ev{1}\else\ifnum\r=3 \def\ev{1}\else\def\ev{0}\fi\fi
        % input: a blue dot when it carries a spike
        \ifnum\ev=1 \fill[flowStep] (-0.57,\yy+\sh/2) circle (0.06);
        \else \draw[black!45, line width=0.6pt] (-0.57,\yy+\sh/2) circle (0.045);
        \fi
        \ifnum#1<2
          \foreach \c in {0,1} {
            \pgfmathsetmacro\xx{-0.42+\c*\sw}
            \ifcase#1
              % frame-based: every synapse; grey = a product by zero
              \ifnum\ev=1 \path[on] (\xx,\yy) rectangle ++(\sw,\sh);
              \else \path[waste] (\xx,\yy) rectangle ++(\sw,\sh); \fi
            \or
              \ifnum\ev=1 \path[on] (\xx,\yy) rectangle ++(\sw,\sh);
              \else \path[off] (\xx,\yy) rectangle ++(\sw,\sh); \fi
            \fi
          }
        \else
          % dendrites: each neuron column splits into its two branches
          % (x ranges of the branches: see the frames below)
          \foreach \xa/\xb in {-0.41/-0.235, -0.215/-0.04, 0.04/0.215, 0.235/0.41}
            \path[fill=white, draw=black!18, line width=0.4pt]
              (\xa,\yy) rectangle (\xb,\yy+\sh);
        \fi
      }
      % dendrites: each event adds one MAC per neuron, to the branch of its
      % tag (x2: branch 2 of both neurons; s1: branch 1 of neuron 1 and
      % branch 2 of neuron 2), so the step still has 4 MACs
      \ifnum#1=2
        \foreach \r/\xa/\xb/\col in {1/-0.215/-0.04/flowN1b, 1/0.235/0.41/flowN2b,
                                     3/-0.41/-0.235/flowN1a, 3/0.235/0.41/flowN2b}
          \fill[\col] (\xa,{0.51-(\r+1)*\sh}) rectangle (\xb,{0.51-\r*\sh});
        % one solid frame per branch, in its color
        \foreach \xa/\xb/\col in {-0.41/-0.235/flowN1a, -0.215/-0.04/flowN1b,
                                  0.04/0.215/flowN2a, 0.235/0.41/flowN2b}
          \draw[\col, line width=1pt] (\xa,-0.51) rectangle (\xb,0.51);
      \fi
      % the two neurons above their columns
      \foreach \c in {0,1}
        \fill[flowStep] ({-0.42+(\c+0.5)*\sw},0.64) circle (0.07);
    }},
    % ---- Step 1: a point neuron becomes a dendritic neuron
    pics/neurons/.style={code={
      % point neuron
      \draw[black!75, line width=0.8pt]
        (-0.86,0.55) -- (-0.52,0.30) (-0.88,0.30) -- (-0.52,0.30)
        (-0.86,0.05) -- (-0.52,0.30);
      \draw[black!75, line width=0.8pt, -{Stealth[length=3pt]}]
        (-0.52,0.30) -- (-0.18,0.30);
      \fill[flowStep] (-0.52,0.30) circle (0.12);
      % dendritic neuron: two branches, each with its own state; a white
      % halo under each branch keeps it visible on the red background
      \foreach \col/\w in {white/2.9pt, flowN1a/1.4pt}
        \draw[\col, line width=\w]
          (-0.06,-0.02) -- (0.15,-0.18) (-0.05,-0.30) -- (0.15,-0.18)
          (0.15,-0.18) -- (0.40,-0.44);
      \foreach \col/\w in {white/2.9pt, flowN1b/1.4pt}
        \draw[\col, line width=\w]
          (-0.06,-0.86) -- (0.15,-0.70) (-0.05,-0.58) -- (0.15,-0.70)
          (0.15,-0.70) -- (0.40,-0.44);
      \fill[white] (0.15,-0.18) circle (0.075);
      \fill[white] (0.15,-0.70) circle (0.075);
      \fill[flowN1a] (0.15,-0.18) circle (0.055);
      \fill[flowN1b] (0.15,-0.70) circle (0.055);
      \draw[black!75, line width=0.8pt, -{Stealth[length=3pt]}]
        (0.40,-0.44) -- (0.84,-0.44);
      \fill[flowStep] (0.40,-0.44) circle (0.12);
      % from point to dendritic
      \draw[black!65, line width=0.8pt, -{Stealth[length=3.2pt]}]
        (-0.52,0.06) to[bend right=35] (-0.20,-0.52);
    }},
  ]
  % ------------------------------------------------ platform of each step
  \fill[band] (0.00, 0.00) rectangle (1.92,-0.42);
  \node at (0.96,-0.21) {GPU};
  \fill[band] (2.16, 0.00) rectangle (8.40,-0.42);
  \node at (5.28,-0.21) {FPGA, bit-exact};
  % ------------------------------------------------------------- panels
  % \up = upper half, accuracy: flowAcc!10 point model, flowAcc!55 dendritic
  % \lo = lower half, energy per sample: highest 70, lower 42, low 18, lowest 5
  \foreach \i/\x/\t/\lo/\up in {%
      1/0.96/{Richer\\neurons}/{flowEn!70}/{flowAcc!55},
      2/3.12/{FP32\\primitives}/{flowEn!42}/{flowAcc!55},
      3/5.28/{\pname{}}/{flowEn!5}/{flowAcc!10},
      4/7.44/{Dendrites\\on \pname{}}/{flowEn!18}/{flowAcc!55}} {
    % two-tone background, clipped to the rounded panel outline
    \begin{scope}
      \clip[rounded corners=3pt] ({\x-0.96},-3.60) rectangle ({\x+0.96},-0.62);
      \fill[\up] ({\x-0.96},-2.11) rectangle ({\x+0.96},-0.62); % upper half
      \fill[\lo] ({\x-0.96},-3.60) rectangle ({\x+0.96},-2.11); % lower half
    \end{scope}
    \node[panel] (p\i) at (\x,-2.11) {};
    \node[num] at (\x,-0.62) {\i};
    \node[title] at (\x,-0.90) {\t};
  }
  \pic at (0.96,-2.33) {neurons};
  \pic at (3.20,-2.40) {layer=0};
  \pic at (5.36,-2.40) {layer=1};
  \pic at (7.52,-2.40) {layer=2};
  \node at (3.12,-3.08) {12 MACs};
  \node at (5.28,-3.08) {4 MACs};
  \node at (7.44,-3.08) {4 MACs};
  % ---------------------------- the challenge or RQ of each step, on its panel
  \foreach \x/\tg in {1.05/Challenge 1, 3.12/RQ1, 5.28/RQ2, 7.44/RQ3}
    \node[tag] at (\x,-3.60) {\tg};
  % ------------------------------------------------------------ the flow
  \foreach \a/\b in {p1/p2, p2/p3, p3/p4}
    \draw[chev] ([xshift=-3pt]\a.east |- 0,-2.11) -- ([xshift=0.5pt]\b.west |- 0,-2.11);
  % ------------- Challenge 2 (GPU efficiency): Step 2 removes the per-step
  % kernel cost of the GPU, Step 3 the work on inputs that carry no spike
  \draw[flowRQ, line width=0.9pt] (p2.west |- 0,-3.94) -- ++(0,-0.15)
                                   -| (p3.east |- 0,-3.94);
  \node[tag] at (4.20,-4.09) {Challenge 2};
  % ------------------------------------------------ legend heat bars
  % same color ranges as the panels
  \def\barfont{\fontsize{8}{9}\selectfont\bfseries}
  \def\endfont{\fontsize{6.5}{7.5}\selectfont}
  % accuracy: point model (light) -> dendritic model (full)
  \shade[left color=flowAcc!10, right color=flowAcc!55]
    (0.60,-4.88) rectangle (3.20,-4.60);
  \draw[black!40, line width=0.5pt] (0.60,-4.88) rectangle (3.20,-4.60);
  \node[font=\barfont] at (1.90,-4.47) {Accuracy};
  \node[font=\endfont, anchor=east] at (0.55,-4.74) {low};
  \node[font=\endfont, anchor=west] at (3.25,-4.74) {high};
  % energy per sample, log scale: light (low) -> full (high)
  \shade[left color=flowEn!5, right color=flowEn!70]
    (5.20,-4.88) rectangle (7.80,-4.60);
  \draw[black!40, line width=0.5pt] (5.20,-4.88) rectangle (7.80,-4.60);
  \node[font=\barfont] at (6.50,-4.47) {Energy per sample};
  \node[font=\endfont, anchor=east] at (5.15,-4.74) {low};
  \node[font=\endfont, anchor=west] at (7.85,-4.74) {high};
\end{tikzpicture}%
  }
  \Description{Four stacked boxes linked by arrows, one per step of the approach: neuronal models, exact building blocks, SHARP, and dendritic neurons on SHARP; on the right of each box, the challenge or research question that the step answers.}
  \vspace{-2mm}
  %\caption{The four steps of our approach, each with the challenge or research question of \Cref{sec:introduction} that it answers. Every accelerator reproduces the ordered reference of Step~2 bit for bit.}
  \caption{The four steps of our approach. The upper half of each step shades its accuracy, the lower half its energy per sample. The shared reflect the changes in accuracy and power for the models deployed in each steps of our approach. Every accelerator reproduces the ordered reference of Step~2 bit for bit.}
  \label{fig:flow}
  \vspace{-3mm}
\end{figure}
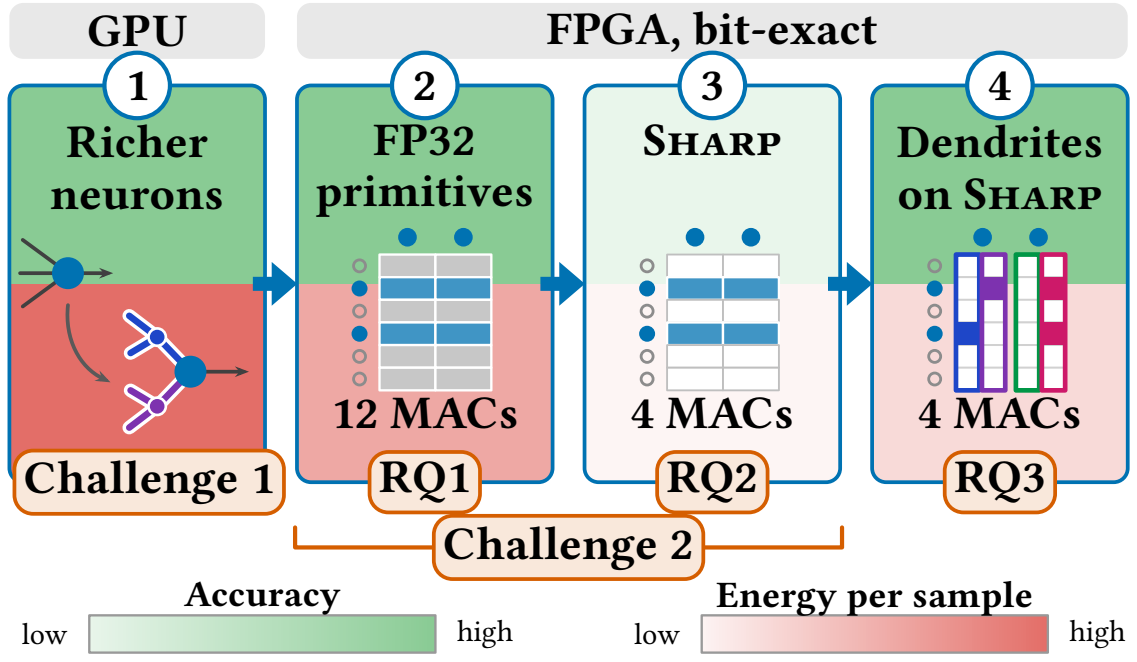

Our approach answers the two challenges and the three RQs %research questions 
of \Cref{sec:introduction} in %three 
four steps (\Cref{fig:flow}). \textbf{Step~1}: To address the first challenge, the limited accuracy and the lack of temporal dynamics of point neurons, we design and train, on GPU, a \pmodel{} and a %gated, 
\dmodel{} with learned branch conductances %beside a \pmodel{} 
(\Cref{sec:sw_models}). \textbf{Step~2}: To answer RQ1, we fix the {\tt FP32} operations of each trained model in an \emph{ordered reference} that the hardware must reproduce bit for bit (\Cref{sec:export}), and build both models from a library of brain-inspired primitives into a frame-based accelerator running on FPGA. This accelerator addresses the second challenge %of \Cref{sec:introduction} 
because it avoids the fixed cost that the GPU pays to start a kernel for every operation of every step. However, %, but, 
like the GPU, it evaluates every synapse at every step, including the synapses whose input is zero (\Cref{sec:frame}). \textbf{Step~3}: To answer RQ2, we further improve our frame-based FPGA accelerator into \pname{}, an event-driven FPGA accelerator that processes only the inputs that carry a spike (\Cref{sec:sharp}). \textbf{Step~4}: To answer RQ3, we extend \pname{} to support dendritic neurons without adding work for each input spike (\Cref{sec:dendrites_sharp}).
%\Cref{sec:implementation} describes how we implement and verify each step.

\subsection{Step 1: Point Models to Dendritic Models}% old title: From Point Models to Richer, Brain-Inspired Models
\label{sec:sw_models}

To address the first challenge of \Cref{sec:introduction}, we train two spiking models on GPU: a \pmodel{}, built from point neurons, and a \dmodel{}, which gives each neuron $k$ dendritic branches. % with their own time constants and learnable conductances. 
Both models are \textbf{recurrent SNNs} (\Cref{sec:background}). 
% We opt for a recurrent approach because speech recognition depends on context that spans the whole utterance, %prompting 
% therefore we make each layer feed its output spikes back into itself at the subsequent time step so %that past temporal history %continuously 
% %informs 
% that current processing accounts for temporal history.

\smallskip

\noindent\textbf{Point model.}
The \pmodel{} is a recurrent layer of $H$ LIF neurons (\Cref{sec:background}) %Each LIF neuron has a single accumulator, which is its membrane potential $u_t$. %At every timestep $u_t$ decays by a factor $\alpha$, % and the weights of synapses that received a spike are added to it. 
%At every time step, $u_t$ decays by a factor $\alpha$ and accumulates the weights of all actively firing synapses.
%The neuron fires if $u_t$ crosses the threshold $\vartheta$, after which $\vartheta$ is subtracted from $u_t$. A small  $\alpha$ restricts the neuron's memory to recent time steps, whereas an $\alpha$ close to 1 supports longer memory. The limitation of this models is that it has a single $\alpha$, therefore each neuron is constrained to a fixed temporal integration dynamic.
Each neuron filters its input with a single leak factor $\alpha$: a small $\alpha$ keeps only the last few steps in memory, while an $\alpha$ close to {\bf 1} integrates over a long window. In %our 
\pmodel{}, $\alpha$ is a scalar shared across all neurons and %is 
fixed at network construction. % and shared by all neurons, so 
The whole layer follows a single time scale, %which limits 
limiting its applicability to %it on 
tasks whose information spans several time scales, such as speech.

\smallskip

\begin{figure}
    \centering
    \begin{subfigure}{0.58\columnwidth}
        \centering
        \includegraphics[scale=0.16]{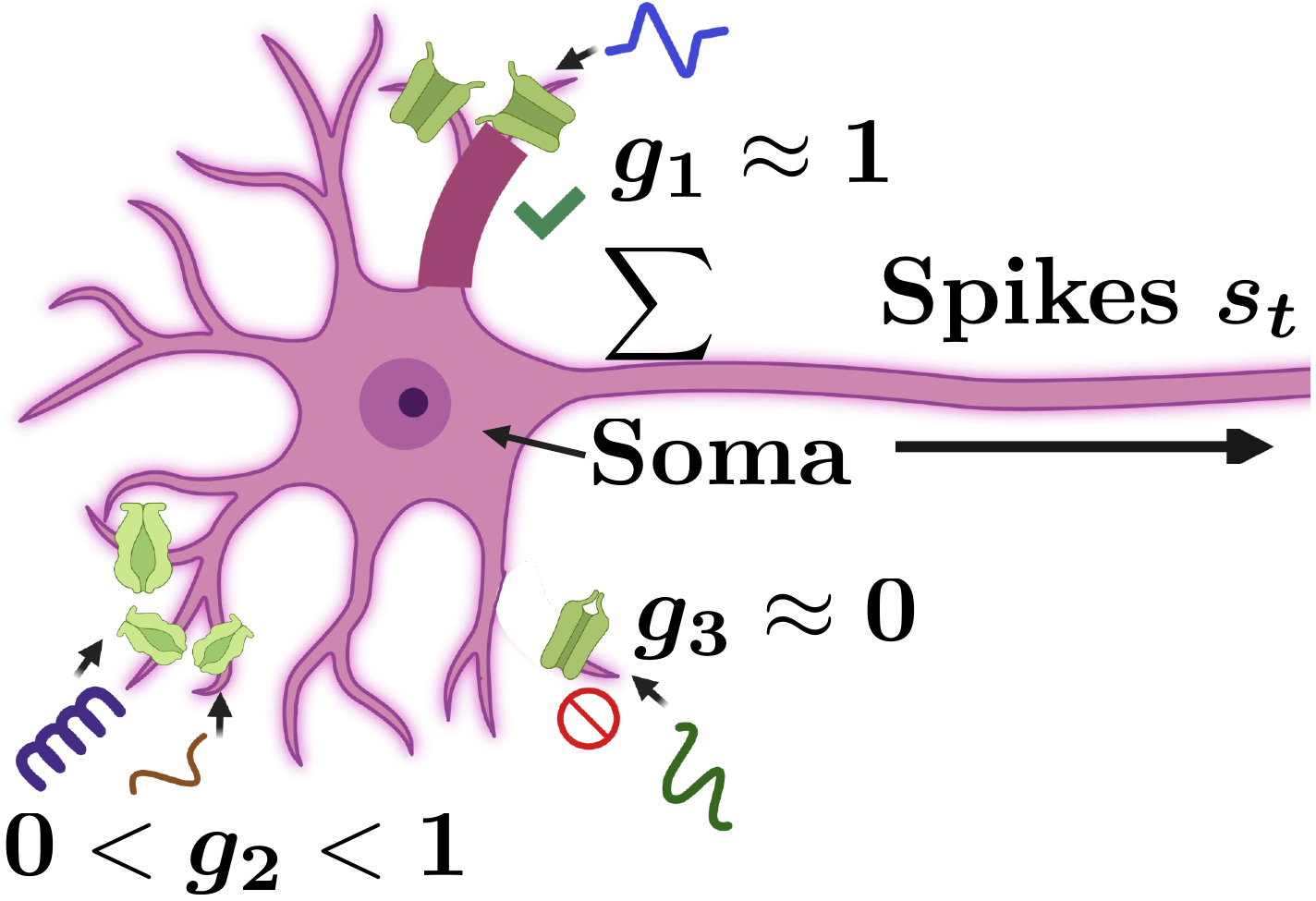}
        \caption{\textbf{Dendritic branches with conductances.}}
        \label{fig:gated_scheme_1}
    \end{subfigure}
    \hfill
    \begin{subfigure}{0.37\columnwidth}
        \centering
        \includegraphics[scale=0.3]{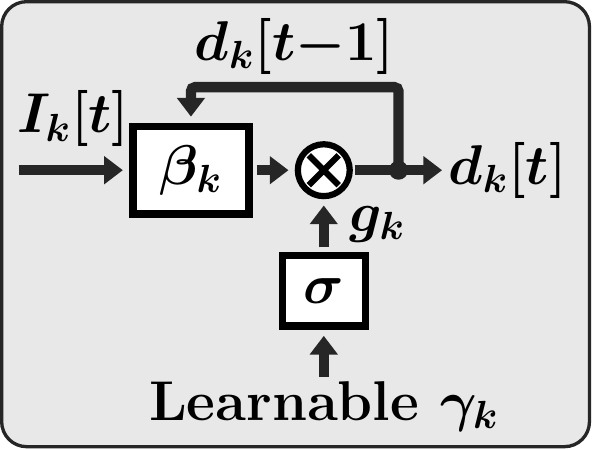}
        \caption{\textbf{Conductance-gated branch.}}
        \label{fig:gated_scheme_2}
    \end{subfigure}
    \vspace{-3mm}
    \caption{\textbf{Learned Dendritic Conductances.} \dmodel{} scales each dendritic branch by a learned conductance $g_k \in (0,1)$.
    (\subref{fig:gated_scheme_1}) A branch with $g_k \approx 1$ passes its input, one with $0 < g_k < 1$ attenuates it, and one with $g_k \approx 0$ suppresses it; the soma then sums the branches ($\Sigma$) and emits spikes $s_t$.
    (\subref{fig:gated_scheme_2}) The conductance $g_k = \sigma(\gamma_k)$, with $\gamma_k$ learnable, scales the low-pass update of the branch state $d_k[t]$.}
    \label{fig:gated_schemes}
    \vspace{-5mm}
\end{figure}

\noindent\textbf{Dendritic model.}
Following DH-SNN~\cite{zheng2024dhsnn}, we extend the \pmodel{} by equipping each neuron with $K$ \emph{dendritic branches}. %We split the single accumulator into $K$ smaller ones. 
The $S$ synapses %\rreva{add a small sentence defining synapses in backgrouund} 
of the neuron are divided into $K$ disjoint groups of $S/K$ synapses, and each group %is wired to one branch, which keeps its own state register $d_k$ and its own current $I_k$. At every timestamp, the branch updates $d_k$ and $I_k$ by:
wires to a dedicated branch, %acting 
which acts as a first-order IIR low-pass filter with its own current, $I_k$, its own state register, $d_k$. At each timestep, the branch updates $d_k$ and $I_k$ by:
\begin{equation}
  d_k[t] = \beta_k\, d_k[t-1] + (1-\beta_k)\, I_k[t],
  \quad
  I_k[t] = \sum_{i \in \mathcal{G}_k} w_i\, s_i[t],
  \label{eq:branch}
\end{equation}
where $\mathcal{G}_k$ is the set of synapses of branch $k \in K$, $s_i[t] \in \{0,1\}$ is the input spike, and $\beta_k \in (0,1)$ is a decay factor learned separately for each branch. Then, the states of these branches are summed in the soma (\Cref{fig:gated_scheme_1}), which we model as a $K$-input adder tree followed by the update of the membrane potential and a comparator against the threshold. The soma follows the LIF dynamics of \Cref{sec:background}, but the input current is replaced by the sum of the branch states scaled by $1 - \alpha$, where $\alpha$ is no longer fixed as in the \pmodel{}, but learned separately for each neuron, in $(0,1)$:
\begin{equation}
  u_t = \alpha\, u_{t-1} + (1-\alpha) \sum_{k=1}^{K} d_k[t] - \vartheta\, s_{t-1}
  \label{eq:soma}
\end{equation}
%The main difference between our \dmodel{} and DH-SNN is that we equip each dendritic branch $k$ with a learned conductance $g_k = \sigma(\gamma_k)$, and we set $\gamma_k$ aas learnable parameter.
Unlike DH-SNN~\cite{zheng2024dhsnn}, which sums all branches with equal weight, our \dmodel{} equips each branch $k$ with a learned conductance scaling factor $g_k = \sigma(\gamma_k) \in (0,1)$. %The parameter $\gamma_k$ is trained via BPTT alongside synaptic weights, 
$\gamma_k$ is trained alongside the neuronal weights, and it allows %gradient descent 
the neuron to modulate information flow, by suppressing uninformative branches ($g_k \to 0$) or amplifying relevant ones ($g_k \to 1$).
Applying this conductance scales the entire branch update~(\Cref{fig:gated_scheme_2}):
\begin{equation}
  d_k[t] = g_k\left(\beta_k\, d_k[t-1] + (1-\beta_k)\, I_k[t]\right)
  \label{eq:branch-gated}
\end{equation}
Crucially, $g_k$ introduces zero %hardware 
overhead during inference as it %. Because $g_k$ 
is static after training. We fold $g_k$ %directly 
into the branch coefficients; therefore, at inference, %time, 
each branch %still 
requires only two scalar multipliers:
\begin{equation}
  d_k[t] = p_k\, d_k[t-1] + q_k\, I_k[t], \quad p_k = g_k\beta_k,\quad q_k = g_k(1-\beta_k)
  %~(\Cref{fig:gated_scheme_1}).
  \label{eq:folded}
\end{equation}
%At inference time, each branch still requires only two scalar multipliers, preserving the exact datapath cost of the un-gated baseline.

%\smallskip

\noindent\textbf{Network and readout.}
%Each neuron receives every input channel, plus the spikes that all neurons of its layer emitted at the previous step. %this goes to example:
%We number the synapses of a neuron with the input channels first and the neurons of its layer next.
%We group neurons into recurrent layers. Depending on the different task, we may use two types of layers: the forward layer reads the frames in time order, the backward layer reads them in reverse order. These layers form the network.
%Neurons within each recurrent layer receive all feed-forward input channels alongside intra-layer recurrent spikes emitted at the previous time step. 
Depending on the task, we configure the network with either \textbf{unidirectional} or \textbf{bidirectional} recurrence: {\em a unidirectional layer processes frames strictly in forward chronological order}, whereas {\em a bidirectional layer combines a forward-time layer and a reverse-time layer to integrate past and future context simultaneously}.
The network classifies \emph{samples}, which are sequences of inputs over time. We divide each sample into \emph{frames}, which are units of the input. %and a step is one update of the network: we present each frame for one or more steps, so the network can update several times on the same input.
%\rreva{img of this}
The network processes each frame over multiple discrete steps to allow state updates. A final \textbf{readout} layer then maps spikes to class scores by analyzing %consuming 
%looking at 
$\vec{\mathbf{s}}_f$, the mean spike activity of each neuron across the duration of frame $f$. In %our two-layer 
the bidirectional network, $\bar{\mathbf{s}}_f$ concatenates the pooled spikes from both layers for that frame.

For the \dmodel{}, the readout behaves
as follows. %a leaky integrator:
\begin{equation}
  \vec{\mathbf{y}_f} = \vec{{\alpha}_{\mathrm{out}}} \odot \vec{\mathbf{y}_{f-1}} + (\vec{1}-\vec{{\alpha}_{\mathrm{out}}}) \odot \left(W_{\mathrm{out}}\,\vec{\mathbf{s}}_f + \vec{\mathbf{b}_{\mathrm{out}}}\right)
  \label{eq:readout}
\end{equation}
where $\vec{\mathbf{y}_f}$ is the class score vector at frame $f$, and $W_{\mathrm{out}}$ and $\vec{\mathbf{b}_{\mathrm{out}}}$ denote the readout weights and biases. The vector $\vec{{\alpha}_{\mathrm{out}}} \in (0,1)^C$, contains a learned decay factor for each class $c \in C$, and $\odot$ denotes the element-wise product. Through this leaky recurrence, class scores accumulate temporal context across consecutive frames. In contrast, the \pmodel{} uses a %an instantaneous 
linear readout without leak:
\begin{equation}
  \vec{\mathbf{y}_f} = W_{\mathrm{out}}\,\vec{\mathbf{s}}_f + \vec{\mathbf{b}_{\mathrm{out}}}
  \label{eq:readout-point}
\end{equation}
For both models, predictions are made by taking the $\mathrm{argmax}$ over scores. Depending on the task, we can evaluate this classification %is evaluated 
either frame by frame using $\vec{\mathbf{y}_f}$, or at the level of the utterance, by pooling scores across all frames.

\subsection{Step 2: From Reference to Accelerator} %old title: From an Ordered Reference to a Frame-Based FPGA Accelerator
\label{sec:frame}\label{sec:export} %two labels to mantain concistency with old writing

%To answer RQ1, we %first need to 
%define the %exact result 
%unique, bit-exact reference output that the hardware must reproduce: an ordered reference of each trained model to fix %, which fixes 
%the order of every \texttt{FP32} operation. %We then build both models from one library of blocks and check them against this reference.
%We then build a library of compute primitives %blocks, check each block against this result, 
%and compose the blocks into a first, frame-based, FPGA accelerator for both models of Step 1.
To answer RQ1, we fix an ordered reference of each trained
model and build both models from one library of primitives into a frame-based FPGA
accelerator.

\smallskip

\noindent\textbf{Ordered reference.}
%To define one unique, bit-exact reference output, we fix the order of every \texttt{FP32} operation of each trained model of Step 1. This is needed because 
\texttt{FP32} addition is not associative: evaluating the same sum in a different order alters the least significant bits, %and our recurrent models can compound these tiny errors over time until the states completely diverge.
and in our recurrent models a different last bit can flip a spike, which changes every later step, resulting in different final accuracy. %We call the result an \emph{ordered reference}. It fixes four orders. 
Our \emph{ordered reference} therefore fixes four orders. \emph{First}, each current $I_k[t]$ starts from its bias and adds the products $w_i\,s_i[t]$ in ascending synapse index (\Cref{eq:branch}). \emph{Second}, the $K$ branch states of a neuron are summed by a balanced adder tree, for example $((d_1{+}d_2){+}(d_3{+}d_4))\allowbreak{+}((d_5{+}d_6){+}(d_7{+}d_8))$ for $K = 8$ (\Cref{eq:soma}). \emph{Third}, \Cref{eq:soma} adds three terms, which \texttt{FP32} can sum in three different orders. We keep the order of our training code which follows the arithmetic operation order of~\Cref{eq:soma}, so that the ordered reference stays as close as possible to the trained model. %: we first add the decayed potential $\alpha\,u_{t-1}$ and the scaled branch sum $(1-\alpha)\sum_k d_k[t]$, and only then subtract the reset $\vartheta\,s_{t-1}$. 
\emph{Fourth}, all sigmoids are evaluated once after training, so the coefficients $p_k$ and $q_k$ of \Cref{eq:folded} and $\alpha$ and $(1 - \alpha)$ of \Cref{eq:soma} are constants. This way, the hardware needs no sigmoid circuit and reads the same constants as the ordered reference. %, bit for bit.

\smallskip

\noindent\textbf{Primitive library.}
To build both models from one library, we split their equations into six \emph{brain-inspired primitives}. Each primitive is a hardware block that computes one operation of Step 1 (\Cref{sec:sw_models}). The \emph{dense affine} computes the input current of a point neuron: the weighted sum of all its inputs, plus a bias (\Cref{sec:background}). The \emph{indexed affine} computes a branch current $I_k[t]$ (\Cref{eq:branch}) from the synapses of that branch only. The \emph{branch update} computes the branch states $d_k[t]$ (\Cref{eq:folded}). The \emph{adder tree} sums the $K$ branch states of a neuron (\Cref{eq:soma}). The \emph{LIF update} updates the membrane potential and generates the spike, with \Cref{eq:soma} or with the equation of \Cref{sec:background}. %After a spike, it subtracts the threshold (soft reset), sets the potential to zero (hard reset), or leaves it unchanged. 
The \emph{readout} computes the scores $\mathbf{y}_f$ with \Cref{eq:readout}, or with its linear form. Each primitive is parameterized by its sizes and data type, so the same primitive %block 
serves both models and every network size.

\smallskip

\noindent\textbf{Bit-exactness.}
To decide whether hardware reproduces the ordered reference, we compare their outputs on the same inputs. A primitive is \emph{bit-exact} when for every input, its output equal to those of %its part of 
the ordered reference. %, for every input. 
We formally validate %check every 
each primitive (\Cref{sec:verification}). %before we use it  
An accelerator is bit-exact when its per-frame scores equal those of the ordered reference over a complete test set. A bit-exact accelerator therefore has the accuracy of the ordered reference.

\smallskip

\noindent\textbf{Frame-based FPGA accelerator.}
We compose the primitives to design {\em frame-based} FPGA accelerators for both \pmodel{} and \dmodel{}. Like a frame-based camera, which reads every pixel of every frame, these accelerators processes every input at every step, so its work depends on the size of a frame, not on its content. %Intuitively, these accelerators mimic how GPU computes matrix operations. 
They processes one sample at a time, and they run the two directions of a bidirectional network one after the other. With $L$ outputs per cycle in the affine primitives, a step of a layer takes at least $H \cdot S/L$ cycles, irrespective of %whatever 
the inputs.
% The next step is building a first FPGA accelerator. To do so, we connect the primitives so that the output of each one is the input of the next. 
In a neuron of the \dmodel{}, the indexed affine computes the branch currents, the branch update turns them into branch states, the adder tree sums the states, and the LIF update turns the sum into the membrane potential and the spike. In a neuron of the \pmodel{}, the dense affine computes the input current, and the LIF update turns it into the membrane potential and the spike.%\rreva{images of this flow} 
A layer applies its neurons at every step, and the readout turns the spikes of the layers into scores. %The resulting accelerator evaluates the equations of \Cref{sec:sw_models} as they are written: at every step, the affine primitives multiply every synapse of every neuron by its input, even when that input is zero. 
%A GPU does the same with its matrix operations. We call these accelerators \emph{frame-based}: 
The frame-based accelerator multiplies every synapse by its input at every step, even when that input is zero.

\begin{figure}
  \centering
\definecolor{figTag}{RGB}{213,94,0}%  branches and branch tags
\definecolor{figEvent}{RGB}{0,114,178}% blue: events
\resizebox{\columnwidth}{!}{
\begin{tikzpicture}[
    x=1cm, y=1cm, font=\footnotesize, line cap=round,
    >={Stealth[length=3.2pt,width=2.8pt]},
    wire/.style={black!30, line width=0.4pt},
    branch/.style={black!75, line width=0.7pt},
    syn/.style={circle, fill=black, inner sep=0pt, minimum size=3.6pt},
    synev/.style={circle, fill=figEvent, inner sep=0pt, minimum size=5.4pt},
    gate/.style={draw, fill=white, inner sep=0pt, minimum size=8pt},
    soma/.style={draw, circle, fill=white, inner sep=0pt, minimum size=13pt},
  ]
  % Rows k = 1..6 (entries of z_t) at y = 0, -0.48, -0.96, -1.44, -1.92, -2.40.
  % events
  \fill[figEvent!10] (-0.40,-0.68) rectangle (6.30,-0.28);
  \fill[figEvent!10] (-0.40,-1.64) rectangle (6.30,-1.24);

  %(a) dendritic layer
  \node[anchor=west] at (-0.40,1.02) {\normalsize\textbf{(a)} dendritic layer};
  \node at (1.275,0.66) {neuron 1};
  \node at (2.625,0.66) {neuron 2};
  \node[anchor=east, text=figTag] at (0.62,0.36) {branch};
  \foreach \x/\j in {1.00/1, 1.55/2, 2.35/1, 2.90/2}
    \node[text=figTag] at (\x,0.36) {\j};
  % input lines
  \foreach \y in {0,-0.48,-0.96,-1.44,-1.92,-2.40}
    \draw[wire] (0.72,\y) -- (3.15,\y);
  \node[anchor=east] at (0.62, 0.00) {$x_1$};
  \node[anchor=east, text=figEvent] at (0.62,-0.48) {$\boldsymbol{x_2}$};
  \node[anchor=east] at (0.62,-0.96) {$x_3$};
  \node[anchor=east, text=figEvent] at (0.62,-1.44) {$\boldsymbol{s_1}$};
  \node[anchor=east] at (0.62,-1.92) {$s_2$};
  \node[anchor=east, text=black!55] at (0.62,-2.40) {$0$};
  % branches, gates, somas
  \foreach \x in {1.00,1.55,2.35,2.90}
    \draw[branch] (\x,0.20) -- (\x,-2.81);
  \foreach \x/\n in {1.00/a, 1.55/b, 2.35/c, 2.90/d}
    \node[gate] (g\n) at (\x,-2.95) {$g$};
  \node[soma] (soma1) at (1.275,-3.62) {$\Sigma$};
  \node[soma] (soma2) at (2.625,-3.62) {$\Sigma$};
  \draw[branch] (ga.south) -- (soma1);
  \draw[branch] (gb.south) -- (soma1);
  \draw[branch] (gc.south) -- (soma2);
  \draw[branch] (gd.south) -- (soma2);
  \draw[->, line width=0.6pt] (soma1.south) -- ++(0,-0.40) node[below=-1pt] {$s_1$};
  \draw[->, line width=0.6pt] (soma2.south) -- ++(0,-0.40) node[below=-1pt] {$s_2$};
  % synapses: one per row and neuron
  \foreach \x/\y in {1.00/0, 1.00/-1.92, 1.55/-0.96, 1.55/-2.40,
                     2.35/-0.96, 2.35/-1.92, 2.35/-2.40, 2.90/0}
    \node[syn] at (\x,\y) {};
  \foreach \x/\y in {1.00/-1.44, 1.55/-0.48, 2.90/-0.48, 2.90/-1.44}
    \node[synev] at (\x,\y) {};

  %(b) synapse table of SHARP
  \node[anchor=west] at (3.70,1.02) {\normalsize \textbf{(b)} synapse table of \pname{}};
  \node at (4.40,0.66) {neuron 1};
  \node at (5.70,0.66) {neuron 2};
  % one word per row and neuron: [branch tag | weight]
  \foreach \y/\ta/\tb/\ev in {0/1/2/0, -0.48/2/2/1, -0.96/2/1/0,
                               -1.44/1/2/1, -1.92/1/1/0, -2.40/2/1/0} {
    \foreach \xc/\tg in {4.40/\ta, 5.70/\tb} {
      \fill[figTag!12] ({\xc-0.40},{\y-0.15}) rectangle ({\xc-0.10},{\y+0.15});
      \ifnum\ev=1
        \fill[white] ({\xc-0.10},{\y-0.15}) rectangle ({\xc+0.40},{\y+0.15});
        \draw[figEvent, line width=0.8pt] ({\xc-0.40},{\y-0.15}) rectangle ({\xc+0.40},{\y+0.15});
      \else
        \draw ({\xc-0.40},{\y-0.15}) rectangle ({\xc+0.40},{\y+0.15});
      \fi
      \draw ({\xc-0.10},{\y-0.15}) -- ({\xc-0.10},{\y+0.15});
      \node[text=figTag] at ({\xc-0.25},\y) {\tg};
      \node at ({\xc+0.15},\y) {$w$};
    }
  }
  % legend of a word
  \fill[figTag!12] (4.00,-2.99) rectangle (4.30,-2.69);
  \draw (4.00,-2.99) rectangle (4.80,-2.69);
  \draw (4.30,-2.99) -- (4.30,-2.69);
  \node[text=figTag] at (4.15,-2.84) {$k$};
  \node at (4.55,-2.84) {$w$};
  \node[anchor=west] at (4.86,-2.84) {\normalsize $=$ (branch tag, weight)};
  % cost of the step
  \node[anchor=west] at (3.70,-3.42) {\normalsize 2 events $\times$ 2 neurons $=$ \textbf{4 MACs}};
  \node[anchor=west, text=black!60] at (3.70,-3.80) {\normalsize frame-based step: $2 \times 6 = 12$ MACs};
\end{tikzpicture}%
}
\Description{Left: two neurons, each with two branches, receive six input rows;
two rows carry a spike. Right: the synapse table stores a branch tag and a
weight for every row and neuron; the two spiking rows cost 4 MACs instead of
12.}
\vspace{-4mm}
\caption{Running example. a) dendritic layer with two neurons of two
branches. Each input reaches one branch of each neuron, and $x_2$ and
$s_1$ carry a spike (blue). b) \pname{} stores a branch tag and a weight per
input and neuron, so the two events cost 4 MACs instead of 12.}
  \label{fig:running}
  \vspace{-4mm}
\end{figure}
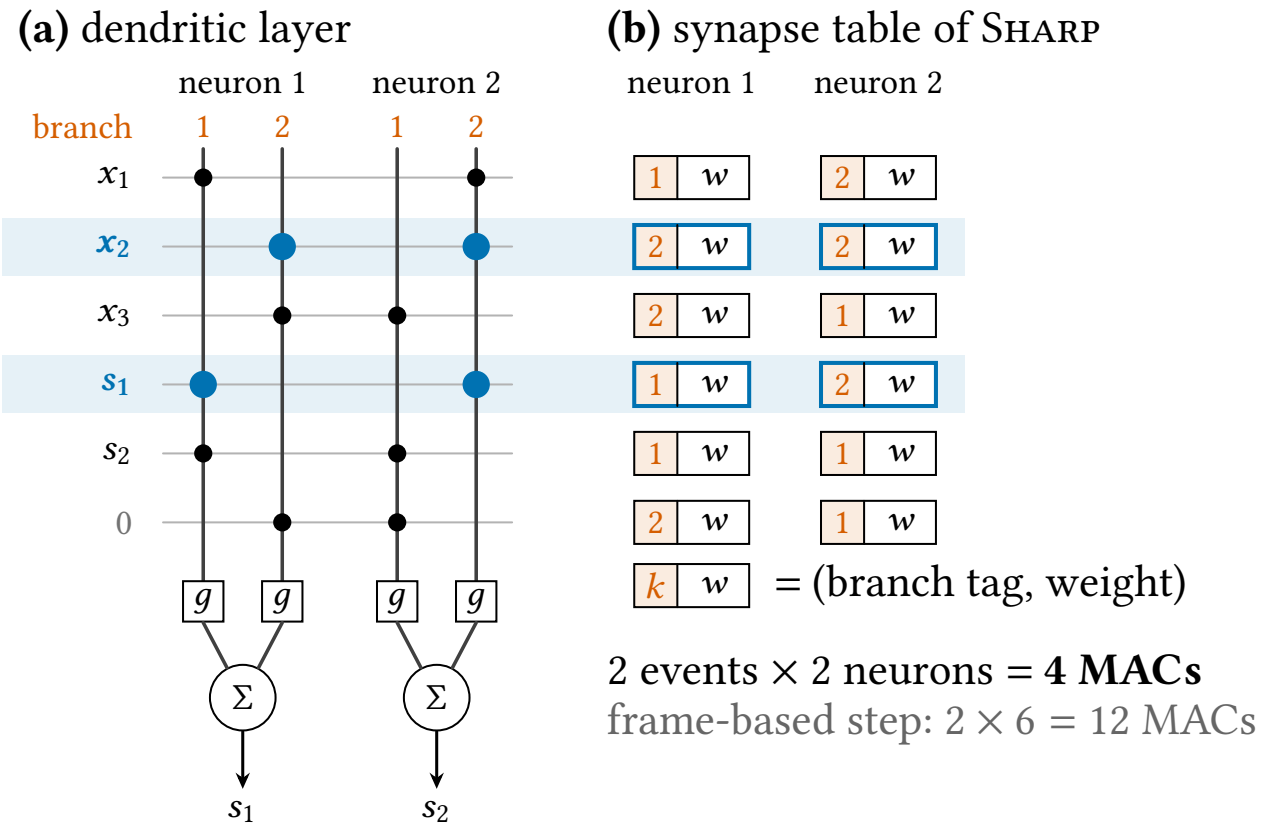

\subsection{Step 3: \pname{}, our Event-Driven Accelerator} %old title: \pname{}, our Event-Driven FPGA Accelerator
\label{sec:sharp}

%The frame-based accelerator %of Step~2 
%avoids %the first cost of the second challenge of \Cref{sec:introduction}, 
%the fixed cost that the GPU pays to start a kernel for every operation of every step. However, %it %it  does not avoid the second cost: 
%every step processes every synapse, whether or not a spike has arrived. 
To answer RQ2, we design \pname{}, which processes only the inputs that carry a spike, and we compare it with the GPU and with the frame-based accelerator, which run the same models on the same FPGA, to separate the gain of skipping inputs from the gain of the FPGA. Here, we describe \pname{} for the \pmodel{}, and Step~4 extends it to the \dmodel{}.

\smallskip

\noindent\textbf{Inputs that carry a spike.}
To estimate how much work an event-driven accelerator can skip, we count the inputs that carry a spike. \Cref{fig:running} shows an% small layer that we %use as a running example: use as 
example: two neurons of two branches each, three input channels, and the two recurrent spikes, at a step in which only $x_2$ and $s_1$ carry a spike. In this example (\Cref{fig:running}a), a frame-based accelerator computes 12 products, but only $x_2$ and $s_1$ are non-zero, so 8 products multiply a zero. Speech inputs are sparse %in the same way: on the datasets that we evaluate 
(\Cref{sec:exp_setup}, \Cref{tab:activity}), a frame of spike inputs activates only 0.9 to 9.5\% of the input channels, and only 3.2 to 17.8\% of the neurons fire at a step, so most inputs from the previous step are zero as well. Dense inputs, such as acoustic features, carry no spikes. When a frame of them lasts several steps, a frame-based accelerator computes the same input products at every step of the frame.

\smallskip

\noindent\textbf{Event-driven accumulation.}
%To process only the inputs that carry a spike, we design %a new accelerator, 
%\pname{}, which computes the input current of each neuron from these inputs alone, instead of from all its synapses. 
Sharp computes the input current of each neuron from the inputs that
carry a spike alone. We call each such input an \emph{event} $(i, v)$, with $i$ its synapse index and $v = s_i[t]$ its value. %Every neuron of the layer reads this input through its synapse $i$.
Every neuron reads input $i$ through its synapse $i$, so for each event \pname{} adds to the input current of every neuron the product $w_i\,v$ of the neuron's weight and the event value. An event therefore costs exactly $H$ MACs, one per neuron, and an input without a spike costs none. To find these weights without a search, \pname{} stores the synapses by input in a \emph{synapse table}, whose row $i$ holds the weight of synapse $i$ of every neuron (\Cref{fig:running}b). In the example, a step with two events, on $x_2$ and $s_1$, costs four MACs instead of 12. To stay bit-exact, \pname{} visits the events in ascending input index, so every current adds the products of the ordered reference in the same order; the products it skips are zero and do not change a sum.

\smallskip

\noindent\textbf{Samples and streams.}
To load the parameters once for several samples, and to run both directions of a bidirectional network together instead of one after the other, \pname{} loads $B$ samples into on-chip memory once and processes them %$B$ samples 
%one at a time. 
together. The two directions do not depend on each other, because each layer feeds back only its own spikes, and different samples are independent. We call the recurrence of one layer on one sample a \emph{stream}, so \pname{} processes $R = B$ streams in a forward network and $R = 2B$ in a bidirectional one. It advances all streams in lockstep: it computes step $t$ of every stream before it starts step $t+1$, and the backward layer counts its steps from the last frame. %The parameters are loaded into on-chip memory once for all $B$ samples.

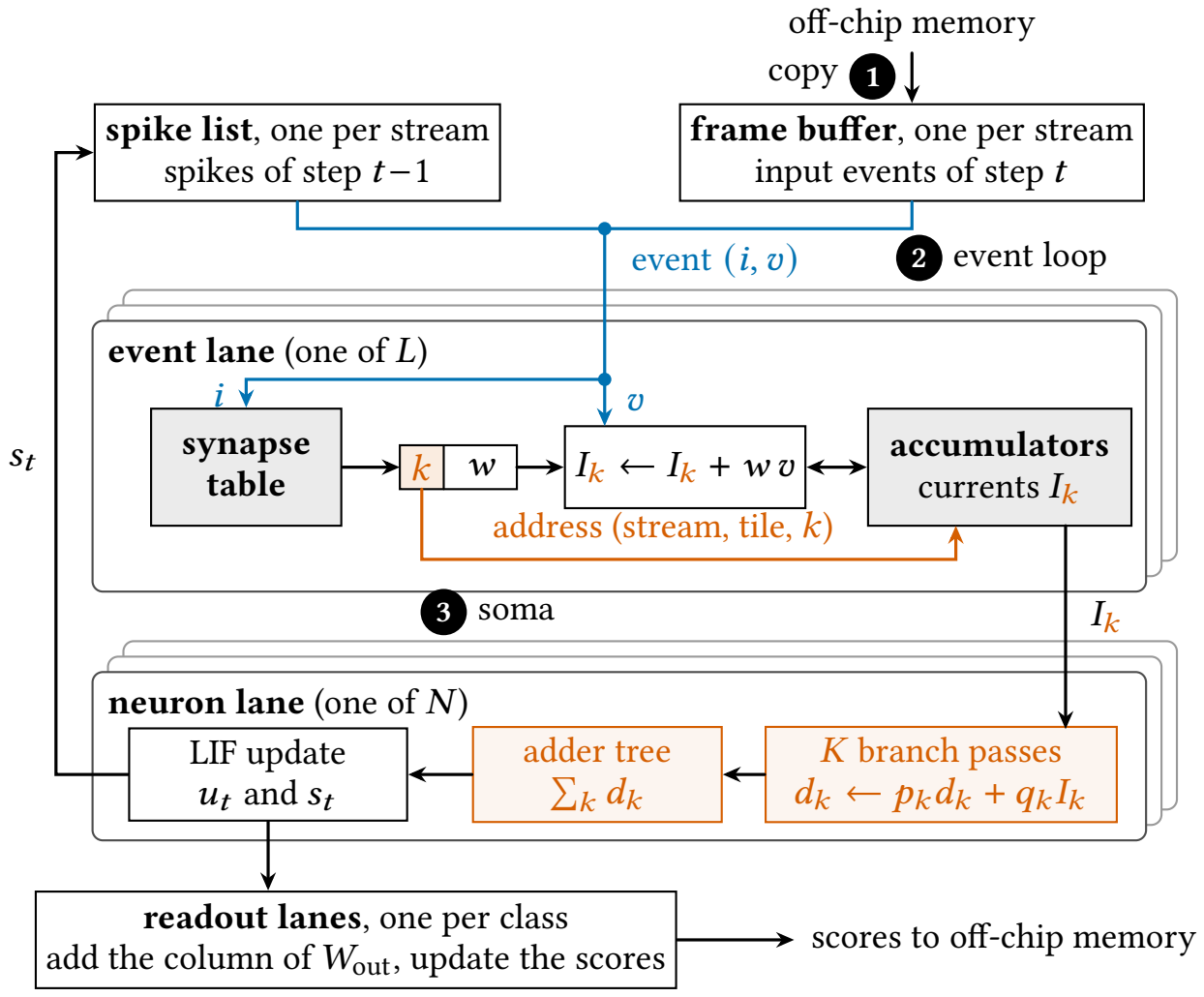
\begin{figure}
  \centering
  % Fig. fig:sharp -- datapath of SHARP for the approach (one column).
% Derived from figures/fig_sharp.tex (left unchanged) with two changes:
%  1. no memory types: "URAM" -> synapse table, "BRAM" -> accumulators
%     (Section 4.3 says which memories hold them);
%  2. everything that Step 4 adds for the dendritic model is vermillion:
%     the branch tag k (also in the address and in the subscript of I_k),
%     the K branch passes, and the adder tree. Step 3 reads the black parts.
% Needs in the preamble: \usepackage{tikz}
%                        \usetikzlibrary{arrows.meta,calc,shadows}
% One event lane and one neuron lane are drawn; the stacked copies behind
% them stand for the L event lanes and the N neuron lanes.
\definecolor{figTag}{RGB}{213,94,0}%    vermillion: added in Step 4 (branches)
\definecolor{figEvent}{RGB}{0,114,178}% blue: events
\begin{tikzpicture}[
    x=1cm, y=1cm, font=\footnotesize, line cap=round,
    >={Stealth[length=3.5pt,width=3pt]},
    flow/.style={->, line width=0.6pt},
    box/.style={draw, fill=white, align=center, inner sep=2pt},
    dbox/.style={draw=figTag, fill=figTag!6, text=figTag, align=center,
                 inner sep=2pt},
    mem/.style={draw, fill=black!8, align=center, inner sep=2pt},
    phase/.style={circle, fill=black, text=white, inner sep=0.6pt,
                  minimum size=9pt, font=\scriptsize\bfseries},
    lane/.style={draw=black!70, fill=white, rounded corners=2pt,
                 double copy shadow={shadow xshift=3pt, shadow yshift=3pt,
                                     draw=black!40, fill=white}},
  ]
  % ------------------------------------------- lanes (drawn first, behind)
  \node[lane, minimum width=7.2cm, minimum height=1.85cm] (el) at (3.75,-2.075) {};
  \node[anchor=north west] at (el.north west) {\textbf{event lane} (one of $L$)};
  \node[lane, minimum width=7.2cm, minimum height=1.15cm] (nl) at (3.75,-4.125) {};
  \node[anchor=north west] at (nl.north west) {\textbf{neuron lane} (one of $N$)};

  % ------------------------------------------------------- event sources
  \node[box, minimum width=2.6cm, minimum height=0.66cm] (sl) at (1.55,0)
       {\textbf{spike list}, one per stream\\spikes of step $t{-}1$};
  \node[box, minimum width=2.6cm, minimum height=0.66cm] (fb) at (5.75,0)
       {\textbf{frame buffer}, one per stream\\input events of step $t$};
  \draw[flow] (5.75,0.68) node[above=-1pt] {off-chip memory} -- (fb.north);
  % phase 1: copy the input events of the frame into the frame buffer
  \node[phase] at (5.48,0.52) {1};
  \node[anchor=east] at (5.36,0.52) {copy};
  % both sources feed the event loop, one event per iteration
  \draw[line width=0.6pt, figEvent] (sl.south) |- (3.65,-0.52);
  \draw[line width=0.6pt, figEvent] (fb.south) |- (3.65,-0.52);
  \fill[figEvent] (3.65,-0.52) circle (1.3pt);
  \node[anchor=west, text=figEvent] at (3.72,-0.74) {event $(i, v)$};
  % phase 2: the event loop sends one event of one stream to one tile
  \node[phase] at (5.80,-0.72) {2};
  \node[anchor=west] at (5.92,-0.72) {event loop};

  % ------------------------------------------------- inside the event lane
  \node[mem, minimum width=1.3cm, minimum height=0.8cm] (uram) at (1.20,-2.15)
       {\textbf{synapse}\\\textbf{table}};
  % word = [branch tag | weight]; the tag is added in Step 4
  \fill[figTag!12] (2.25,-2.30) rectangle (2.55,-2.00);
  \draw (2.25,-2.30) rectangle (3.05,-2.00);
  \draw (2.55,-2.30) -- (2.55,-2.00);
  \node[text=figTag] at (2.40,-2.15) {$k$};
  \node at (2.80,-2.15) {$w$};
  \node[box, minimum height=0.56cm] (mac) at (4.20,-2.15)
       {$I_{\textcolor{figTag}{k}} \leftarrow I_{\textcolor{figTag}{k}} + w\,v$};
  \node[mem, minimum width=1.8cm, minimum height=0.8cm] (bram) at (6.35,-2.15)
       {\textbf{accumulators}\\currents $I_{\textcolor{figTag}{k}}$};
  % the event: index i selects the row, value v enters the multiply-accumulate
  \draw[flow, figEvent] (3.65,-0.52) -- (3.65,-1.87);
  \node[anchor=west, text=figEvent] at (3.68,-1.71) {$v$};
  \fill[figEvent] (3.65,-1.55) circle (1.3pt);
  \draw[flow, figEvent] (3.65,-1.55) -| (uram.north);
  \node[anchor=east, text=figEvent] at (1.17,-1.66) {$i$};
  \draw[flow] (uram.east) -- (2.25,-2.15);
  \draw[flow] (3.05,-2.15) -- (mac.west);
  \draw[<->, line width=0.6pt] (mac.east) -- (bram.west);
  % the branch tag selects the accumulator (Step 4)
  \draw[flow, figTag] (2.40,-2.30) |- (6.05,-2.78) -- (6.05,-2.55);
  \node[anchor=south, text=figTag] at (4.05,-2.79) {address (stream, tile, $k$)};

  % phase 3: the soma updates every neuron with the neuron lanes
  \node[phase] at (2.55,-3.14) {3};
  \node[anchor=west] at (2.67,-3.14) {soma};
  % ------------------------------------------------ inside the neuron lane
  \node[dbox, minimum width=2.4cm, minimum height=0.62cm] (pass) at (5.95,-4.25)
       {$K$ branch passes\\$d_k \leftarrow p_k d_k + q_k I_k$};
  \node[dbox, minimum width=1.7cm, minimum height=0.62cm] (tree) at (3.60,-4.25)
       {adder tree\\$\sum_k d_k$};
  \node[box, minimum width=1.9cm, minimum height=0.62cm] (lif) at (1.35,-4.25)
       {LIF update\\$u_t$ and $s_t$};
  \draw[flow] (6.80,-2.55) -- (6.80,-3.94);
  \node[anchor=west] at (6.86,-3.17) {$I_{\textcolor{figTag}{k}}$};
  \draw[flow] (pass.west) -- (tree.east);
  \draw[flow] (tree.west) -- (lif.east);

  % ------------------------------------------ spikes: next step and readout
  \draw[flow] (lif.west) -- (-0.10,-4.25) |- (sl.west);
  \node[anchor=east] at (-0.10,-2.10) {$s_t$};
  \node[box, minimum width=3.9cm, minimum height=0.66cm] (ro) at (1.95,-5.38)
       {\textbf{readout lanes}, one per class\\add the column of $W_{\mathrm{out}}$, update the scores};
  \draw[flow] (lif.south) -- (lif.south |- ro.north);
  \draw[flow] (ro.east) -- ++(0.8,0) node[right] {scores to off-chip memory};
\end{tikzpicture}%
  \Description{\rreva{to do}}
  \vspace{-2mm}
  %\caption{Datapath of \pname{}. At each iteration, the event loop takes one event $(i, v)$ %, an input event or a spike of the previous step, 
%  for one stream and one group of neurons. Each of the $L$ event lanes reads the word of synapse $i$ from its part of the synapse table, multiplies the weight $w$ by $v$, and adds the product to an accumulator, at the address given by the stream and the group. After the event loop, each of the $N$ neuron lanes updates the membrane and the spike of its neurons, and the spikes enter the spike list of the next step and the readout. Vermillion marks what Step~4 adds for the \dmodel{} (\Cref{sec:dendrites_sharp}): the branch tag $k$, which also selects the accumulator, and the branch passes and the adder tree of the soma.}
%\caption{Datapath of \pname{}.
%(1)~The input events of step~$t$ are copied from off-chip memory to the frame buffer.
%(2)~The event loop takes one event $(i, v)$ per iteration, from the frame buffer or the spike list.
%Index~$i$ selects a row of the synapse table.
%Each of the $L$ event lanes multiplies its weight~$w$ by~$v$ and adds the product to an accumulator.
%(3)~The soma updates the neurons with $N$ neuron lanes.
%The LIF update emits the spikes~$s_t$.
%The spikes enter the spike list of the next step and the readout.
%For each spike, the readout adds a column of $W_{\mathrm{out}}$ to the class scores.
%Orange boxes mark dendritic contributions.
%The branch tag~$k$ selects the accumulator.
%The soma filters the $K$ branches and sums them.}
\caption{Datapath of \pname{}. (1) The input events of each stream are
copied on chip. (2) Each of the L event lanes multiplies the weight of synapse i by
v and adds it to an accumulator. (3) The N neuron lanes update membranes and
spikes, which feed the spike list and the readout. Orange: what Step 4 adds for
the dendritic model.
\vspace{-4mm}} % (\Cref{sec:dendrites_sharp}).}
\label{fig:sharp}
  \label{fig:sharp}
\end{figure}

\smallskip

\noindent\textbf{Datapath.}
To advance every {\em stream} by a time step, the \emph{datapath} of \pname{} %consisting of the arithmetic units and memories, %that compute the input currents, membranes, and spikes of the neurons, 
runs three phases (\blackcircled{1} to \blackcircled{3} in \Cref{fig:sharp}). To update many neurons per cycle, the datapath uses \emph{lanes}: identical copies of a circuit, each working on a different neuron. %, drawn as stacked boxes in the figure. 
In \bem{Phase} \blackcircled{1}, \pname{} copies the input events of the current frame of each stream from off-chip memory into the \emph{frame buffer} of that stream. In \bem{Phase} \blackcircled{2}, the \emph{event loop} computes the input currents of every stream from its events. %, one iteration per cycle. 
It reads the events of a stream in ascending input index: first the input events, from the frame buffer, then the spikes of the previous step from the \emph{spike list} of the stream. The spike list holds the indices of the neurons that fired. The loop has $L$ \emph{event lanes} and splits the $H$ neurons into $M = H/L$ \emph{tiles} of $L$ neurons. Event lane $j$ is one MAC unit that stores its %part of the 
synapse table, the weights of the $j^{th}$ neuron of every tile, and the \emph{accumulators} of these neurons. %The accumulators %: the memory words that 
%hold intermediate values of the %ir 
%input currents during computation. %while the event loop adds products to them. 
Each iteration sends one event $(i, v)$ to all $L$ lanes, and each lane adds $w_i\,v$ to the input current of its neuron in the current tile. An event therefore takes $H/L$ cycles, and a step with $E_t$ events takes $(H/L)\,E_t$ cycles. A frame-based step takes at least $H \cdot S/L$ cycles with the same $L$. %, so the event loop performs the fraction $E_t/S$ of its multiply-accumulates: on average less than 18\% on our datasets (\Cref{tab:activity}). 
In \bem{Phase} \blackcircled{3}, the \emph{soma} updates the membrane and the spike of every neuron with $N$ \emph{neuron lanes}. A neuron lane is a %copy of the 
{\em LIF update} that stores the membranes and spikes of its neurons, so the $N$ lanes update $N$ neurons per cycle, and the soma takes $H/N$ cycles per stream. %The neurons that fire go into the spike list %of the next step 
%and into the readout, which has one lane per class and adds only the columns of $W_{\mathrm{out}}$ of these neurons. %(\Cref{eq:readout}). 
We call $(B, L, N)$ a \emph{design point} of \pname{}.

\smallskip

\noindent\textbf{Event-driven primitives.}
To build the datapath, we design %add 
three additional primitives and verify them (\Cref{sec:verification}). %to the six of Step~2. 
The \emph{event affine} performs the MAC of Phase 2: %in \Cref{fig:sharp}: 
for one event, it adds $w_i\,v$ to the input current of each neuron of a tile. The \emph{spike encoder} writes the neurons that fire into the spike list in Phase 3. The \emph{event readout} adds to the scores the column of $W_{\mathrm{out}}$ of each neuron that fired. %The soma reuses the LIF update of Step~2, and we verify the new primitives like the others (\Cref{sec:verification}).

% \smallskip

% \noindent\textbf{Multiple Compute Units for \pname{}}
% To find how the throughput of \pname{} scales with the area of the FPGA, we replicate it into several \emph{compute units}, which process different samples with the same model (\Cref{sec:impl_sharp}).

\subsection{Step 4: Dendritic Neurons on \pname{}}\label{sec:dendrites_sharp}

To answer RQ3, we extend \pname{} to the \dmodel{} as follows. %in %three 
%two stages. %\bem{First}, a branch tag sends each product of an event to its branch, so an event still costs one MAC per neuron. \bem{Second}, the soma applies the low-pass filter of every branch. \bem{Third}, we count the cycles of a step, to show where the branches add work. %Finally, we run the \pmodel{} on the datapath of Step~3 (\Cref{fig:sharp}), without these extensions, so that we compare the two models on the same accelerator.

\smallskip

\noindent\textbf{Branch tags.}
In Step 3, an event costs one MAC per neuron. To keep this cost for a neuron with $K$ branches, we leverage the synapses are grouped into % use the way the \dmodel{} divides the synapses of a neuron: its groups 
$\mathcal{G}_k$ disjoint groups. The groups %are disjoint and 
cover all its synapses, so every input reaches exactly one branch of each neuron (\Cref{sec:sw_models}). For each event $(i, v)$, \pname{} adds $w_i\,v$ only to the current $I_k[t]$ of the branch $k$ whose group contains synapse $i$. To find this branch, the synapse table stores %, next to each weight $w_i$, 
a $\lceil \log_2 K \rceil$-bit \emph{branch tag} $k$, which selects the current that receives the product (\Cref{fig:running}b). An event costs exactly $H$ MAC, one per neuron, as in Step 3, \textbf{for any number of branches}: on \pname{}, a branch adds state, but no work per event.

\smallskip

%\noindent\textbf{Branch updates in the soma.}
%For each neuron, to apply the low-pass filter of every branch, %(\Cref{sec:sw_models}), 
%the soma of the \dmodel{} updates %, for each neuron, 
%the $K$ branch states $d_k[t]$ with \Cref{eq:folded}. The soma then sums the states with the adder tree, and updates the membrane and the spike with \Cref{eq:soma}. It reuses the branch update, the adder tree, and the LIF update of Step 2. The event loop computes the partial sums of the branches (\Cref{eq:branch}). %and 
%The soma computes their low-pass filters (\Cref{eq:folded}). A neuron lane updates one branch per cycle, so the soma makes $K$ passes over the $H$ neurons (\Cref{sec:impl_dendrites}). With the event loop of Step~3, one step of one stream takes
\noindent\textbf{Branch updates in  soma.} The soma filters the $K$ branch currents into the branch states (\Cref{eq:folded}).
The adder tree sums the states, and the LIF update fires (\Cref{eq:soma}).
A neuron lane updates one branch per cycle, so the soma makes $K$ passes over the $H$ neurons.
With the event loop of Step~3, one step of one stream takes
% \begin{equation}
%   C_t \approx \underbrace{H/L \cdot \, E_t}_{\text{event loop}} \;+\; \underbrace{K \cdot \, H/N}_{\text{soma}}
%   \label{eq:cost}
% \end{equation}
\begin{equation}
  C_t \approx C_{event} + C_{soma}
  \label{eq:cost}
\end{equation}
cycles, with $C_{event} = H/L \cdot \, E_t$ and $C_{soma} = K \cdot \, H/N$, with $K = 1$ for the \pmodel{}. The branches add only the soma term, which grows with $K$ but \textbf{not with the number of events}. %, because every branch state decays at every step.
\section{Implementation}\label{sec:implementation}

%We implement each step of \Cref{sec:approach} on an AMD Alveo U55C with Vitis HLS (\Cref{sec:exp_setup} for more details). {\em Two constraints} shape every hardware choice. Each accelerator must stay bit-exact (\Cref{sec:export}), so we may reorder loops but never the \texttt{FP32} sums. %Additionally, 
%To match the cycle counts derived in \Cref{sec:approach}, %such as \Cref{eq:cost}, 
%each pipelined loop must achieve an \emph{initiation interval} (II) of 1. %($\ie$, it must start a new iteration every clock cycle).
We implement each step of \Cref{sec:approach} with Vitis HLS on an AMD Alveo U55C (\Cref{sec:exp_setup}). We follow {\em two constraints}. 1) Each accelerator must stay bit-exact (\Cref{sec:export}), so we may reorder loops but never \texttt{FP32} sums. 2) Each pipelined loop must reach an \emph{initiation interval} (II) of 1, to match the cycle counts of \Cref{sec:approach}.

\subsection{Step 1: Training Point and Dendritic Models}\label{sec:impl_training}
To implement Step 1 (\Cref{sec:sw_models}), %of our approach (\Cref{sec:sw_models}), 
we train both models on GPU in PyTorch with BPTT and SGT. %(\Cref{sec:background}), 
%with the hyperparameters selected in \Cref{sec:exp_setup}. 
For the \dmodel{}, every synapse of a neuron must belong to exactly one branch. %(\Cref{sec:sw_models}). 
To do so, %we fix this assignment before training: 
before training, we shuffle the synapses of each neuron at random and split the shuffled list into $K$ consecutive parts of equal size, one per branch. %The assignment then stays fixed, and on \pname{} the branch tag of each synapse records it (\Cref{sec:dendrites_sharp}). 
When the number of synapses is not a multiple of $K$, we add zero-input synapses. % whose input is always zero, numbered after all the others. 
They never change the result, and they give every branch $S/K$ synapses, so the {\tt indexed affine} runs the same loop for every branch.
%(\Cref{fig:allo}b). %\rreva{image here}. 
Like DH-SNN, the \dmodel{} initializes each sample with zero branch states and draws membrane, spike, and readout states uniformly from $[0,1)$. % using a fixed seed. shared across the ordered reference and hardware.

\smallskip

\subsection{Step 2: Exporter and Primitives} %and Frame-Based Accelerator}
\label{sec:impl_frame}

\noindent\textbf{Exporter and ordered reference.}
% To implement Step~2 of our approach (\Cref{sec:frame}), we first create an \emph{exporter}. 
An exporter writes the parameters of each checkpoint with the constants of \Cref{sec:export}. For every branch, it also writes synapse indices in ascending order. The ordered reference is a NumPy program that reads these files.

\smallskip

\noindent\textbf{Primitives in Allo.}
To make the primitives generic in the data type and the sizes, we leverage %write them in 
Allo~\cite{chan2024allo}. %, a Python-embedded language that separates a computation from its hardware schedule. %A primitive is an 
%To create 
For each primitive, we define: 1) an Allo template; 2) a schedule that sets the {\tt pipelining}, {\tt unrolling}, and {\tt memory banking};  3) a Python reference against which we test the template. %\Cref{fig:allo} shows the template of each of the six primitives, %with the equation that it computes written below it. 
%along with each equation of \Cref{sec:sw_models} they compute. 
Allo compiles the template and its schedule into HLS C++. %for high-level synthesis (HLS). 
A generator composes the primitives into one accelerator per model and network configuration.

\smallskip

\noindent\textbf{Schedule of the affine primitives.}
%To keep the affine primitives at an II of 1 without reordering their additions, we reorder their loops. The ordered reference adds the products of a current into one accumulator, and an \texttt{FP32} addition takes several cycles, so a loop that adds one product per cycle to the same accumulator stalls. A tree of partial sums would avoid the stall but change the result. We instead run the outer loop over the synapses and the inner loop over $L$ outputs (\Cref{fig:allo}a,b): consecutive cycles update different accumulators, and each output keeps the order of the reference.
To keep the affine primitives at an II of 1 without changing their {\tt FP32} results, we {\tt reorder} %change the order of their 
the loops instead of the order of their additions. In the order of the reference, the inner loop, over the synapses $j$, adds one product per cycle to the same current, %\texttt{I[o]}, 
and each addition must wait for the previous one. %which takes several FP32 cycles. 
A tree of partial sums would avoid the wait but change the result. %Therefore, in the order we choose, 
%In the order we choose, 
By reordering, the inner loop runs over the outputs %$o$ 
and updates a different current in each cycle. This way, no addition waits, and the schedule %unrolls it to 
updates $L$ currents per cycle. %Each current still receives its products in ascending $j$.%, as in the reference.

\smallskip

\noindent\textbf{Host.}
The host program copies the parameters to the card's high-bandwidth memory (HBM) once, then starts the accelerator on one or more sample and collects predictions. We call each start a \emph{launch}.

% To run the frame-based FPGA accelerator described in \Cref{sec:frame}, we create a \emph{host} program. We run the host on the CPU to use the Xilinx Runtime (XRT). The host copies the parameters to the high-bandwidth memory (HBM) of the card once, then starts the accelerator on one or more samples and collects the predictions. We call each start a \emph{launch}.

\smallskip

\noindent\textbf{Two directions.}
With a single datapath, the frame-based accelerator must compute the two layers of a bi-directional network sequentially, %one after the other
reloading the parameter memories in between. Thus, a bidirectional sample costs twice the steps and parameter loads of a forward one. %, plus extra parameter loads. 
\pname{} bypasses %removes 
this limit using {\em streams} (\Cref{sec:sharp}).

% To run a bidirectional network without a second datapath, the frame-based accelerator computes the two layers one after the other, with the same primitives and the same \emph{parameter memories} (the parameter memories are on-chip and %hold 
% store the weights, biases, and coefficients of one layer at a time). The frame-based accelerator first loads the parameters of the backward layer from HBM and runs all its steps, from the last frame to the first. It writes the spikes of each step into a URAM buffer at the position of the forward step of the each frame. It then loads the parameters of the forward layer into the same memories and runs the forward steps. At the end of each frame, the readout combines the forward spikes with the stored backward spikes of that frame (\Cref{eq:readout}). A bidirectional sample therefore costs \textbf{twice} the steps of a forward one, plus a second load of the parameters. % the limit that \pname{} removes with its streams (\Cref{sec:sharp}).
% \pname{} removes this limit using streams (\Cref{sec:sharp}).

\subsection{Step 3: \pname{} Accelerator}\label{sec:impl_sharp}

\noindent\textbf{Event-driven accumulation.}
A dense input frame gives the same input products at every step of the frame. \pname{} instead adds their products once per frame. At the start of a {\em launch}, the event lanes compute the partial sum of every current, added in order of reference, and then keeps them in URAM. The order is valid because the input channels have the lowest synapse indices, so the reference adds all the input products before the recurrent ones. At the end of each step, the soma writes the input partial sum of the next frame into each accumulator in place of the bias.

% To implement %the event-driven accumulation of our approach (\Cref{sec:sharp}) 
% \pname{}'s event driven accumulation for dense inputs, we add their products once per frame. At the start of a launch, the event lanes compute %, for each stream and frame, %the \emph{input partial sum} of every current, defined as the bias plus its input products, in the order of the reference. 
% the \emph{input partial sum} of every current, which is defined as the bias plus the products $w_i x_i$, added in the order of the reference.
% This order is valid because the input channels have the lowest synapse indices, so the reference adds all input products before the recurrent ones. The input partial sums wait in URAM. At the end of each step, the soma reads the input partial sum of the frame of the next step, and writes this partial sum into each accumulator in place of the bias.

\smallskip

\noindent\textbf{Samples and streams.}
The accumulator that an event updates, is only known at runtime resulting in a likely stalled iteration due to its data dependence on prior updates. %This could cause an iteration to be forced to wait for a previous update to its accumulator. 
\pname{} avoids this by interleaving the $R$ streams across $M$ tiles. An accumulator belongs to one stream and one tile, so two of its updates are at least $D = R \cdot M$ iterations apart, a \emph{dependence distance} that we annotate via {\tt pragma}. With $D=8$, the loop reaches an {\tt II} of 1, so every design point has $D \geq 8$, with the smallest $B$ that gives it.

% To implement the samples and streams of our approach (\Cref{sec:sharp}), we interleave the $R$ streams in the event loop, which keeps it at an II of 1. Without interleaving, an iteration could wait for the previous update of its accumulator, and the loop order of the affine primitives does not help here, because the accumulator that an event updates is known only at runtime. Round $e$ of the event loop takes the $e$-th event of every stream and sends it to each of the $M$ tiles in turn, one iteration per stream and tile. An accumulator belongs to one stream and one tile, so two of its updates are at least $D = R \cdot M$ iterations apart, a distance that we declare to the HLS tool with a dependence pragma. With $D = 8$ the loop reaches an II of 1, and with $D = 4$ only an II of 2, so every design point has $D \geq 8$, with the smallest $B$ that gives it. %Streams with fewer events are padded with empty iterations.
% We pad streams with fewer events with empty iterations.

\smallskip

\noindent\textbf{Datapath.}
When a runtime value chooses the bank of an array, %the HLS tool 
Vitis connects every lane to every bank through multiplexers, which congests routing. \pname{} therefore follows a \emph{one-memory rule}: an array shared by several lanes is split only by lane, so each event lane owns a URAM block for its part of the synapse table and a BRAM block for its accumulators. Under this rule, a runtime value only addresses a location inside the memory of one lane, and never selects a memory. The soma appends up to $N$ firing neurons per cycle to the spike list, whose $N$ banks follow the same rule. Each bank picks the firing neuron whose position falls into it, so every write goes to a bank fixed at compile time. Finaly, the readout can compute the scores of a frame only once all of its spikes exist. In a forward network, the event loop of the next step already reads these spikes and also adds their columns of $W_{\mathrm{out}}$. In a bidirectional network, the soma counts the spikes of every neuron in every frame and the readout computes all scores from these counts in one pass after the recurrence.

\smallskip

\noindent\textbf{Compute units (CU).}
For our target %board, the 
Alveo U55C, the HBM %only 
connects to one super logic region (SLR0) directly. Thus, accesses from the other two SLRs on the device must connect to HBM through SLR0, which introduces congestion. % congestive routing. 
To limit this congestion, we forbid CUs from spanning into multiple SLRs, and place at most one within SLR0. %We %also 
%minimize required HBM accesses for each CU by sharing four memory ports. %: the 
Each CU reaches the HBM through only four memory ports, which its arguments share when no loop reads them in the same iteration. %arguments of a CU share four memory ports, and 
Parameters stay on chip between launches, so these ports carry only 32-bit per-launch data. \Cref{sec:exp_setup} lists the number of CUs for each design.

% The HBM sits next to a super logic region (SLR), and with three units, the connections to each congests the routing between SLRs. \pname{} reduces these connections: the arguments of a unit share four memory ports, the parameters stay on chip between launches, and at most one unit sits in the SLR next to the HBM. 

% To implement the compute units of our approach (\Cref{sec:sharp}), we place each unit in one super logic region (SLR), one of the three dies of the device, and we reduce the connections of the units to the HBM, which sits next to one SLR. With three units, these connections congested the routing between the SLRs. The arguments of a unit therefore share four memory ports, two arguments sharing a port only if no loop reads both in the same iteration; the parameters stay on chip between launches, so the ports carry only 32-bit per-launch data; and at most one unit sits in the SLR next to the HBM. With these changes, several units route on one device; \Cref{sec:exp_setup}%\rreva{need to add this in exp setup} 
% lists the number of units of each design. The host sends the launches to the units in turn.

\subsection{Step 4: Dendritic Neurons on \pname{}}\label{sec:impl_dendrites}

\noindent\textbf{Branch tags.}
%To implement the branch tags of our approach (\Cref{sec:dendrites_sharp}) 
% Without breaking the one-memory rule, w
We store each tag next to its weight and make it part of the accumulator address in the event lane that receives the product (\Cref{sec:sharp}). %, in the BRAM of the event lane (\Cref{sec:sharp}). Each word of the synapse table packs the tag with the \texttt{FP32} weight into 64 bits. %One accumulator bank per branch would let the tag, read at runtime, select a bank: we built this version, and the router could not connect the multiplexers that every lane needed in front of the $L \cdot K$ banks. 
With the tagged % in the 
address, each lane reads and writes one BRAM per cycle, so branches cost only memory depth.

\smallskip

\noindent\textbf{Branch updates in the soma.}
%To implement the branch updates in the soma of our approach (\Cref{sec:dendrites_sharp}), 
A neuron lane reads the $K$ accumulators of a neuron, %one 
one per cycle, as %because 
they share one BRAM with read port, %, which has one read port: 
%Hence the 
yielding $K$ passes of the soma. 
%Because the $k$ accumulators of a neuron share a single-read port BRAM
In the same cycle, the lane writes the bias of the branch into the accumulator that it reads, so the next event loop starts from the bias without a separate reset.

\subsection{Verification}\label{sec:verification}

\noindent\textbf{Formal equivalence.}
 %, which states each computation without optimizations. 
%To prove that a design is bit-exact for every input, we compare its HLS code, gneerated by Allo, 
To prove that a design is bit-exact for every input, we compare its HLS code with %C statements of 
the ordered reference, using %the equivalence checker 
{\tt PAST}~\cite{past2024pouchet}. %The two give the same bits when they perform the same FP32 operations, on the same operands, in the same order, because IEEE~754 rounding to nearest gives each operation a single result. 
For each output, we build with %PAST 
the compute graph of the {\tt FP32} operations that compute it in each program, and %we 
check that the two graphs are identical. We run the loops with their real bounds with symbolic values, %and keep all values symbolic, 
so the proof holds for every input and  spike, %included, and 
We prove each design with its own sizes.

\smallskip

\noindent\textbf{What we prove.}
%To cover both accelerators, 
We prove each primitive against its %part of the 
ordered reference, and one step of a layer against one step of the reference. We leverage {\em correct-by-construction} to avoid explicitly proving for a whole sample~\cite{yang2024cbc}. %{\em We do not prove a whole sample}: in \pname{}, the work of a step depends on the spikes of the previous step, so the unrolled program changes with the input. Instead, {\em one step} is proven for every input. %and 
%Each step starts from the states of the previous one, so by induction the accelerator matches the reference at every step. 
For the event-driven primitives, the reference skips the products by zero, as \pname{} does. This leaves every {\tt FP32} sum unchanged when the weights are finite and no bias is $-0$~\cite{ieee754}, which we check on every exported model: a product by zero is then $\pm 0$, a sum that starts from a bias other than $-0$ never becomes $-0$, and adding $\pm 0$ changes no other value.

\smallskip

\noindent\textbf{Controls.}
To demonstrate the proofs' validity, we run three controls, each addressing a scenario in which a proof could succeed despite hardware errors.
%To show that the proofs are meaningful, we run three controls, each against one way in which a proof could pass while the hardware is wrong. 
\bem{First}, the checker must identify wrong programs. We create \emph{mutants} %, copies of the code with one change, 
with ten %standard 
mutation operators~\cite{demillo1978hints,jia2011analysis}, \eg, replace an arithmetic or a comparison operator, swap %or replace 
an operand or an array, shift a subscript, reverse or shorten a loop, change a constant, or delete an assignment. Some mutations do not change %alter no 
output. %, such as swapping the two operands of a product, 
We keep only those mutants whose outputs differ from those of the reference on the same inputs, and {\tt PAST} must reject every one of them. %(\Cref{sec:results}). 
\bem{Second}, {\tt PAST} compares the HLS code with C statements of the ordered reference. We check that these C statements give the same bits as the NumPy reference on typical, extreme, and zero inputs. \bem{Third}, the HLS tool may {\tt fuse} %merge 
a multiplication and an addition, %into one fused MAC, 
resulting in one {\tt FP32} rounding and an altered {\tt FP32} result. % which rounds once instead of twice and so changes the FP32 result, while 
However, the proven C code still contains two operations. We check that %no 
synthesis report contains no such fused MACs. %one.

% \smallskip

% \noindent\textbf{Tests on the board.}
% To check the parts of a design that lie outside the proven code, such as the host, the transfers, and the states passed between steps, we run every design on the board over the complete test set and require its per-frame scores to equal those of the ordered reference.
\begin{table}
  \caption{Datasets. SHD and SSC bin the spikes of each utterance into frames of 1 and 10\,ms; a TIMIT sample is a segment of 100 frames of MFCC features, scaled with their minimum and maximum over the training set. Activity on the complete test sets, measured with the ordered reference: the share of the input channels that are non-zero in a frame, and the share of the neurons that spike at a step.}
  \label{tab:datasets}\label{tab:geometry}\label{tab:activity}
  \footnotesize
  \setlength{\tabcolsep}{4pt}
  \begin{tabular}{lrrr}
    \toprule
                                    & SHD                & SSC             & TIMIT           \\
    \midrule
    Task                            & digits             & commands        & phones          \\
    Classes                         & 20                 & 35              & 61              \\
    Test samples                    & 2{,}264            & 20{,}382        & 4{,}787         \\
    Decision per                    & utterance          & utterance       & frame           \\
    \midrule
    Input channels                  & 700, binary        & 700, counts     & 39, MFCC        \\
    Frames $\times$ steps per frame & 1{,}370 $\times$ 1 & 100 $\times$ 1  & 100 $\times$ 10 \\
    Steps per sample                & 1{,}370            & 100             & 1{,}000         \\
    \midrule
    Active input channels           & 0.9\%              & 9.5\%           & dense           \\
    Firing rate, \pmodel{}          & 4.7\%              & 13.7\%          & 17.8\%          \\
    Firing rate, \dmodel{}          & 3.2\%              & 9.8\%           & 13.9\%          \\
    \bottomrule
  \end{tabular}
\end{table}

\section{Experimental Setup}\label{sec:exp_setup}

%\rreva{REVISION NEEDED}

\noindent\textbf{Datasets.} %We evaluate models and accelerators on three speech datasets (\Cref{tab:geometry}). SHD and SSC~\cite{cramer2022heidelberg} contain spoken words, converted into spikes on 700 channels by a model of the inner ear. SHD %holds the 
%contains digits from zero to nine in English and German, 20 classes, with 8{,}156 training and 2{,}264 test samples. SSC %holds 
%contains 35 spoken commands, with 75{,}466 training, 9{,}981 validation, and 20{,}382 test samples. In both, a sample is an \emph{utterance}, the recording of one spoken word. TIMIT~\cite{garofolo1993timit} contains read sentences, labeled with one of 61 phones per frame. Each frame holds 39 MFCC features, and a sample is a segment of 100 frames of a sentence, with 4{,}787 test samples.
We use SHD, SSC~\cite{cramer2022heidelberg}, and TIMIT~\cite{garofolo1993timit} (\Cref{tab:datasets}) because they are heterogenous tasks and range from sparse spikes to dense features, short to long samples, and words to phones. %Many prior accelerators report them, so we can compare against the state of the art. 

\smallskip

\noindent\textbf{Model training}
%To choose the network of each dataset, we train the \dmodel{} with every combination of $H \in \{64, 128, 256\}$ neurons per layer and $K \in \{4, 8, 16\}$ branches per neuron. We train each of these 16 configurations for 50 epochs, after which its validation accuracy no longer improves, and we keep the configuration with the highest validation accuracy. %SHD has no validation split, so we hold out part of its training samples for validation. We then train the chosen configuration as described below. \Cref{sec:results} reports the accuracy of every configuration.
%Before building the accelerators, we train both \pmodel{} and \dmodel{} in PyTorch~\cite{paszke2019pytorchimperativestylehighperformance} on GPU, with BPTT, surrogate gradients (\Cref{sec:background}), and 
We train both models of \Cref{sec:sw_models} with 3 seeds, for 50 epochs with $K \in \{4, 8, 16\}$ branches per neuron and $H \in \{32, 64, 128, 256\}$ neurons per layer. Accelerators run seed 0. %THIS GOES TO EXP RESULT: Our hardware implements $K = 8$: the branch tag has 3 bits, and the adder tree of the ordered reference sums 8 branch states. Among the configurations with $K = 8$, we choose $H$ by weighing accuracy against the cycles per step of \Cref{eq:cost}. On SSC, $H = 128$ is the most accurate. On SHD and TIMIT, a larger $H$ would gain at most 2.7 points of accuracy for 2.7 to 5 times more cycles per step. We then train the chosen configuration as described below.
%We train each model with three seeds and report the mean and standard deviation of its test accuracy; the accelerators run the seed-0 checkpoints.

\smallskip

\noindent\textbf{Platforms.} %We compare model inference on both GPU and FPGA. We use an NVIDIA\textsuperscript{\textregistered} RTX 6000 Ada GPU, and a AMD\textsuperscript{\textregistered} Alveo U55C FPGA~\cite{u55c}.
We run inference on an NVIDIA RTX 6000 Ada GPU, and AMD Radeon AI PRO R9700 GPU, and an AMD Alveo U55C FPGA~\cite{u55c}. %, %whose device 
%which has 1.30\,M LUTs, 9{,}024 DSP slices, 2{,}016 BRAM and 960 URAM blocks in three SLRs, and 16\,GB of HBM2. 
All platforms run the same trained checkpoints with the same seeded initial states. On the GPUs, we run both models in PyTorch 2.13 %with CUDA 13.0, 
in {\tt FP32} with {\tt TF32} disabled, %and deterministic algorithms, 
at batches of 1 and 64 samples. %On the FPGA, 
We use Vitis 2024.1 to build the FPGA kernels. %with . %, and a host program written in C++ with the XRT runtime drives the card. 
We run both models on the frame-based accelerators (\Cref{sec:frame}), %which process one sample per launch at 8 outputs per cycle, REPETITIVE
and on \pname{} (\Cref{sec:sharp}). %, which processes $B$ samples per launch and updates $L$ neurons per cycle in the event loop and $N$ in the soma. REPETITIVE

\smallskip

\noindent\textbf{Designs.}
We compare the FPGA designs of \Cref{tab:configs}. %The frame-based accelerator (\Cref{sec:frame}) processes one sample per launch. 
%We build it with $L = 32$ (which are   %affine outputs per cycle; we build it with $L = 32$, 
%the event lanes of \pname{} for both models). For the \dmodel{}, we also build it with $L = 8$. %, which is faster on SSC (\Cref{sec:res_speed}). 
We build the frame-based accelerator with $L = 32$ for both models, and with $L = 8$ for the
\dmodel{}.
We build \pname{} with $L = 32$ lanes, in two variants.
\emph{\pname{}-1} is \pname{} with one compute unit and the smallest $B$ that gives $D = 8$ (\Cref{sec:impl_sharp}). %; both models run on it. 
\emph{\pname{}-max} runs the \dmodel{} on the most compute units that we could fit on a single U55C. %implement: %, each processing its own samples: 
\textbf{Five units} on TIMIT, because every unit reaches the HBM through the SLR next to it, which therefore fits only one unit, while each of the other two SLRs fits two. \textbf{Three units} on SHD and SSC, because their units are larger than %those of 
TIMIT's (27 to 28\% LUTs of an SLR, against 22\% in the HLS estimate), %and three units already congest the routing enough to lower the clock of SHD to 207\,MHz.
and three units already lower the SHD clock to 207\,MHz through routing congestion.

\begin{table}[t]
  \caption{The FPGA designs that \Cref{sec:results} compares. Top: the design point $(B, L, N)$ of \pname{}-1, which \pname{}-max replicates, and the compute units of \pname{}-max. Bottom: the clock that each design reached after place and route, rounded down to whole MHz, for a target of 300\,MHz. The frame-based accelerator has $B = 1$ and $N = 2$.}
  \label{tab:configs}
  \footnotesize
  \setlength{\tabcolsep}{4pt}
  \def\rowsep{\noalign{{\color{black!22}\hrule height 0.3pt}\vskip-0.3pt}}
  
  \begin{tabular}{llrrr}
    \toprule
                          &                & SHD         & SSC        & TIMIT      \\
    \midrule
    \multicolumn{2}{l}{\pname{}: $(B, L, N)$} & (1, 32, 8) & (1, 32, 8) & (1, 32, 8) \\
    \multicolumn{2}{l}{\pname{}-max: compute units} & 3     & 3          & 5          \\
    \midrule
    \multicolumn{2}{l}{\emph{Clock (MHz)}} &            &            &            \\
    Frame-based, $L = 8$  & \dmodel{}      & 300         & 300        & 277        \\ \rowsep
    Frame-based, $L = 32$ & \dmodel{}      & 300         & 300        & 240        \\
                          & \pmodel{}      & 300         & 300        & 300        \\ \rowsep
    \pname{}-1            & \dmodel{}      & 300         & 294        & 291        \\
                          & \pmodel{}      & 300         & 300        & 300        \\ \rowsep
    \pname{}-max          & \dmodel{}      & 207         & 287        & 276        \\
    \bottomrule
  \end{tabular}
  \vspace{-5mm}
\end{table}

\smallskip

%\noindent\textbf{Baselines.}
%We compare \pname{}-1 and \pname{}-max against the GPU at batch 1 and 64, respectively, on latency, throughput, and energy per sample, to test whether the FPGA outperforms the GPU in both regimes. We compare \pname{}-1 against the frame-based accelerators, which run the same models on the same FPGA with the same arithmetic, on throughput and energy per sample, to isolate the gain of event-driven processing. We compare \pname{} against published accelerators only on the datasets and metrics that each of them reports, to position it among prior designs, which differ in device, precision, and network. \rreva{all refs} We compare \pname{}-1 on accuracy, latency, power, and resources with Spiker+~\cite{carpegna}, FeNN~\cite{fenn}, FeNN-DMA~\cite{fenn-dma}, Chen et al.~\cite{chen}, and QUANTISENC~\cite{quantisenc} on SHD, and with Zhao et al.~\cite{zhao2025axonal} and Jeziorek et al.~\cite{jeziorek2026graph} on SSC. On TIMIT, no spiking FPGA accelerator reports results, so we compare \pname{}-max on energy and throughput per frame with ESE~\cite{han2017ese}, an FPGA accelerator of recurrent networks. Finally, we compare the \dmodel{} against the \pmodel{} on the same hardware, on accuracy and energy per sample, to measure what the dendrites cost and what they add.

\noindent\textbf{Comparisons.}
We compare the \dmodel{} on the GPUs (in eager PyTorch and compiled with torch.compile and CUDA or HIP graphs), and on the four FPGA designs of \Cref{tab:configs}, each against all others (\Cref{sec:res_speed}); both models on the frame-based accelerator with $L = 32$ and on \pname{}-1 (\Cref{sec:res_tradeoff}); and \pname{} with the following baseline %published 
accelerators: %. of \Cref{tab:baselines}, on the metrics that each reports: 
Spiker+~\cite{carpegna}, FeNN-DMA~\cite{fenn-dma}, and Chen et al.~\cite{chen} on SHD, Zhao et al.~\cite{zhao2025axonal} on SHD and SSC, and TrueNorth~\cite{akopyan2015truenorth} and ESE~\cite{han2017ese} on TIMIT. Additionally, we compare each of our designs end-to-end with the ordered reference.

\smallskip

\noindent\textbf{Metrics.}
%We report accuracy over the complete test sets: the share of utterances classified correctly on SHD and SSC, and of frames on TIMIT. \emph{Latency} is the mean time from launching a batch to its results, so at batch $B$ every sample waits for the whole batch. \emph{Throughput} is the number of test samples divided by the \emph{dataset wall time}, the duration of the timed inference loop. On the FPGA, this loop covers the transfer of the inputs to the card, the launches, and the transfer of the scores back. On the GPU, it covers the transfer of every batch, the forward pass, and the decisions. On both platforms, loading the data, converting it into event lists, and checking the results against the references are outside the loop. \emph{Power} is the mean power of the card or board under load, without the host. XRT reports the power of the whole FPGA card once per second, and \texttt{nvidia-smi} reports that of the GPU board every 200\,ms. \emph{Energy} per sample is that power times the dataset wall time, divided by the number of samples. Every FPGA design is deterministic, so its accuracy does not vary between runs, and every throughput and energy value aggregates a complete test set of 2{,}264 to 20{,}382 samples depending on the dataset. We also report it per correct decision.
We benchmark on:
1)~\emph{accuracy} (\%), the share of test utterances on SSC/SHD, or frames on TIMIT, classified correctly. %, or of
%frames on TIMIT;
2)~\emph{latency} (ms), the mean time from launching a batch to its results;
3)~\emph{throughput} (samples/s), the number of test samples divided by the \emph{dataset
wall time}, $\ie$, the duration of the timed inference loop. %, which includes
%host--device transfers but not data loading;
4)~\emph{power} (W), the mean power of the FPGA card or GPU board under load,
without the host; and
5)~\emph{energy efficiency} (samples/J), the number of samples divided by this
power times the dataset wall time, $\ie$, the inverse of the energy per sample.
%We run each design 100 times on the complete test set and report the mean. The standard error of each mean power is below 0.8\% on the FPGA and 4.3\% on the GPU.
We run each design 100 times on the complete test set and report the mean; the standard error of the mean power is below 0.8\% on the FPGA and 4.3\% on the GPU.

\section{Experimental Results}\label{sec:results}

%\rreva{usual boilerplate goes here}
%T%o answer the RQs of \Cref{sec:introduction}, 
%We first 
We choose the best parameters for the \dmodel{}
(\Cref{sec:model_selection}), answer RQ1--RQ3
(\Cref{sec:res_exactness,sec:res_speed,sec:res_tradeoff}), compare
\pname{} with prior work and show resources utilization %of our designs 
(\Cref{sec:res_published,sec:res_resources}).

\subsection{Model Selection}\label{sec:model_selection}

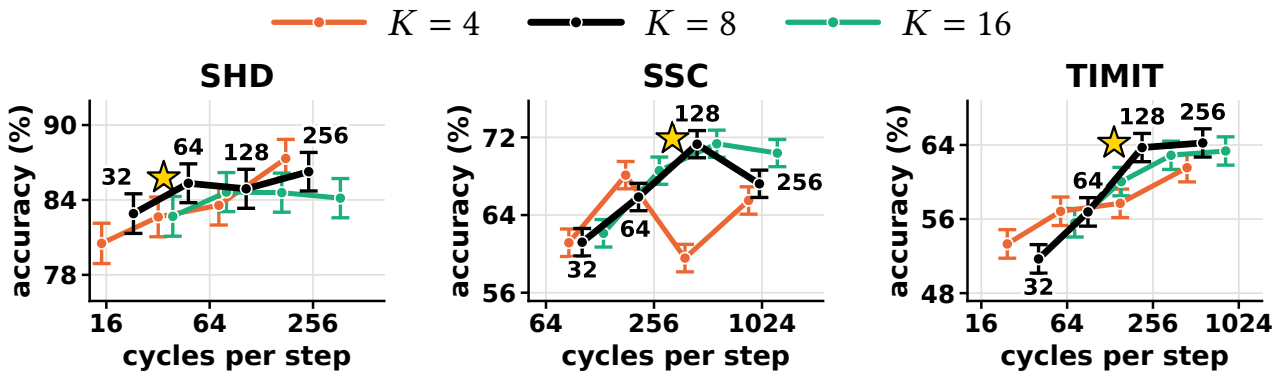
\begin{figure}%[t]
  \centering
  \definecolor{sweepfour}{HTML}{EB6834}%
  \definecolor{sweepeight}{HTML}{000000}%
  \definecolor{sweepsixteen}{HTML}{1BAF7A}%
  \begin{tikzpicture}[x=1mm, y=1mm, font=\footnotesize,
      entry/.style={line width=1pt, line cap=round},
      dot/.style={draw=white, line width=0.3pt}]
    \draw[entry, sweepfour] (0, 0) -- (6, 0);
    \filldraw[dot, fill=sweepfour] (3, 0) circle[radius=1.1pt];
    \node[anchor=west, inner sep=0pt] at (7.5, 0) {$K = 4$};
    \draw[entry, sweepeight, line width=1.3pt] (17, 0) -- (23, 0);
    \filldraw[dot, fill=sweepeight] (20, 0) circle[radius=1.1pt];
    \node[anchor=west, inner sep=0pt] at (24.5, 0) {$K = 8$};
    \draw[entry, sweepsixteen] (34, 0) -- (40, 0);
    \filldraw[dot, fill=sweepsixteen] (37, 0) circle[radius=1.1pt];
    \node[anchor=west, inner sep=0pt] at (41.5, 0) {$K = 16$};
  \end{tikzpicture}\par\vspace{1mm}
  \includegraphics[width=0.15\textwidth]{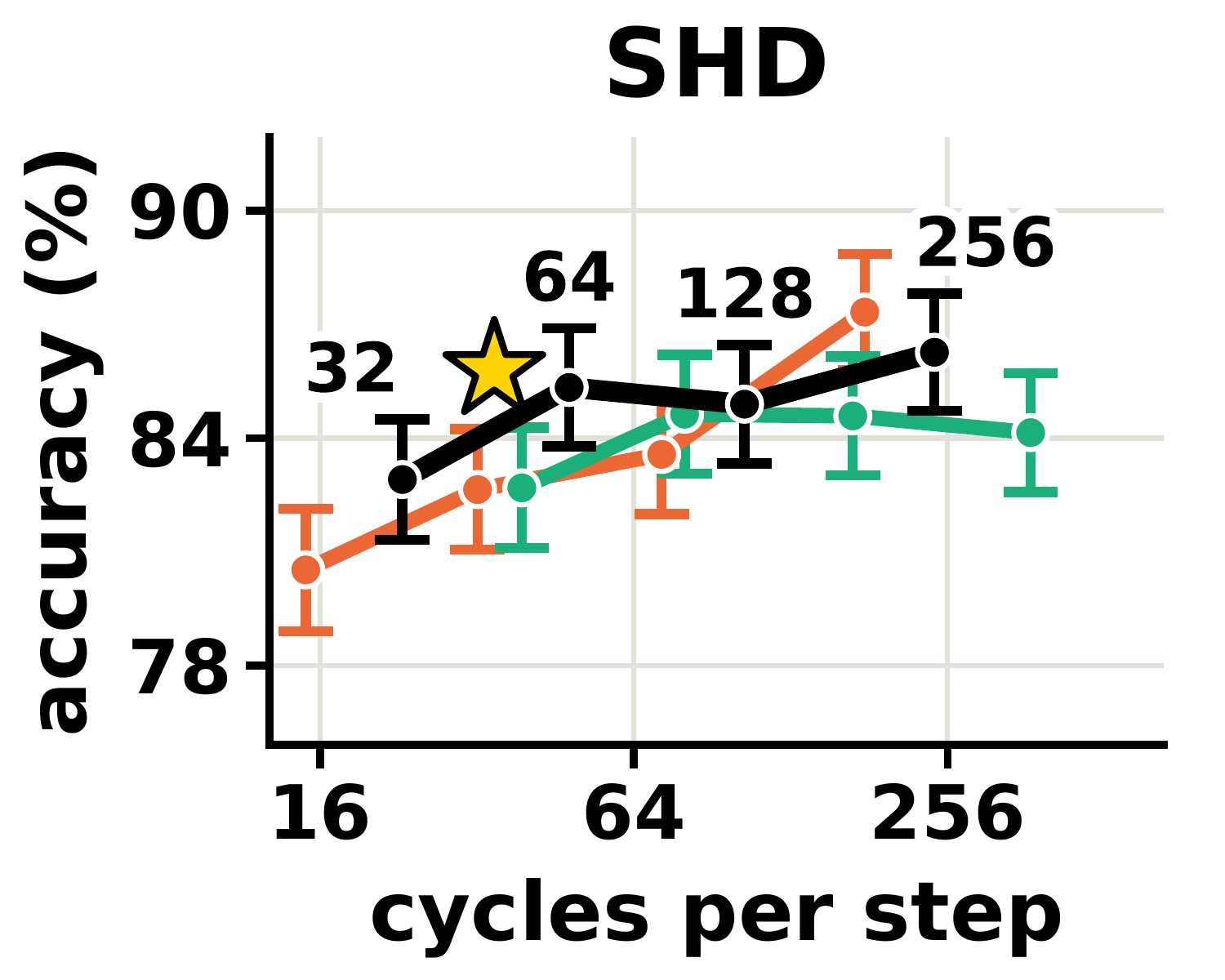}
  \hfill
  \includegraphics[width=0.15\textwidth]{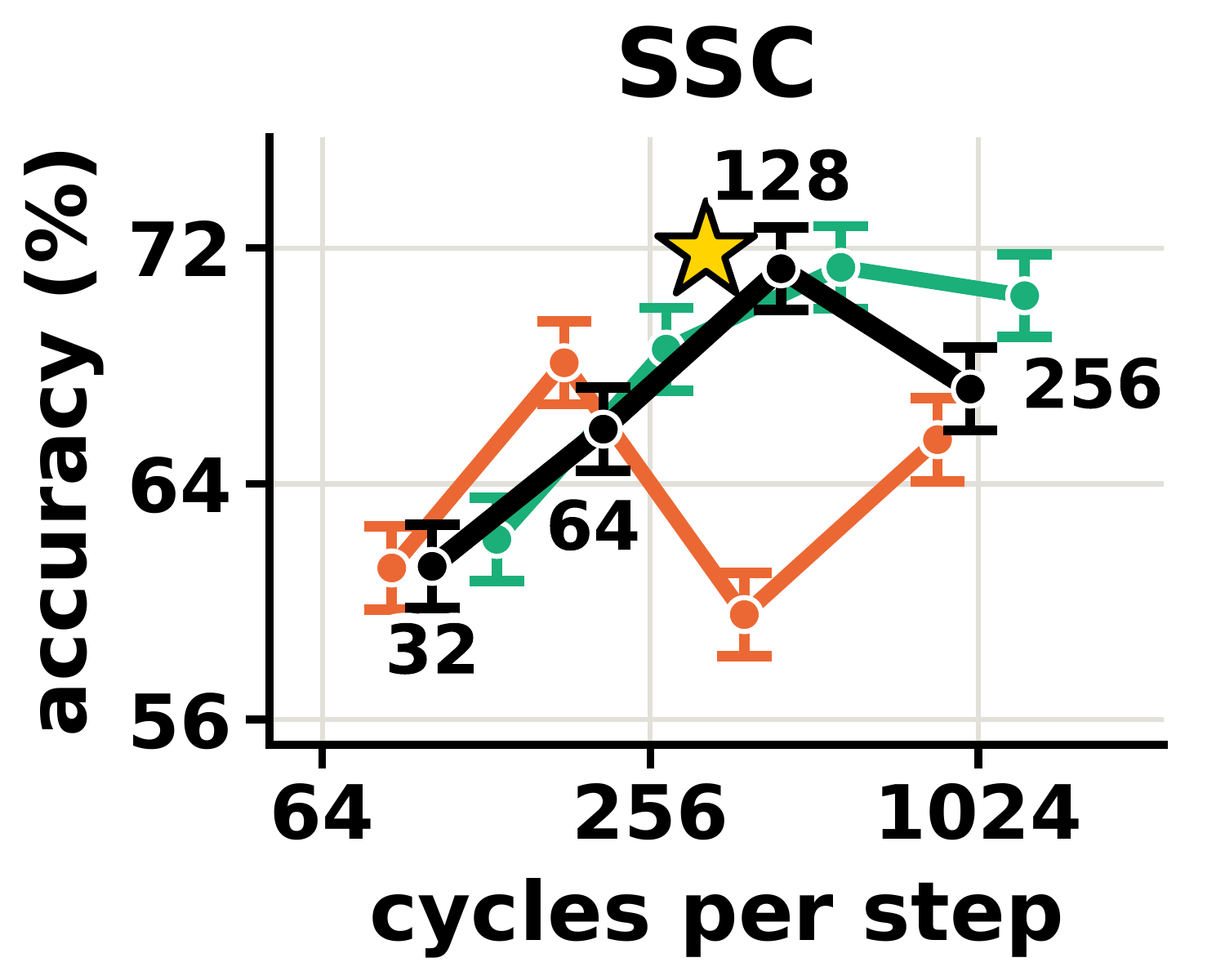}
  \hfill
  \includegraphics[width=0.15\textwidth]{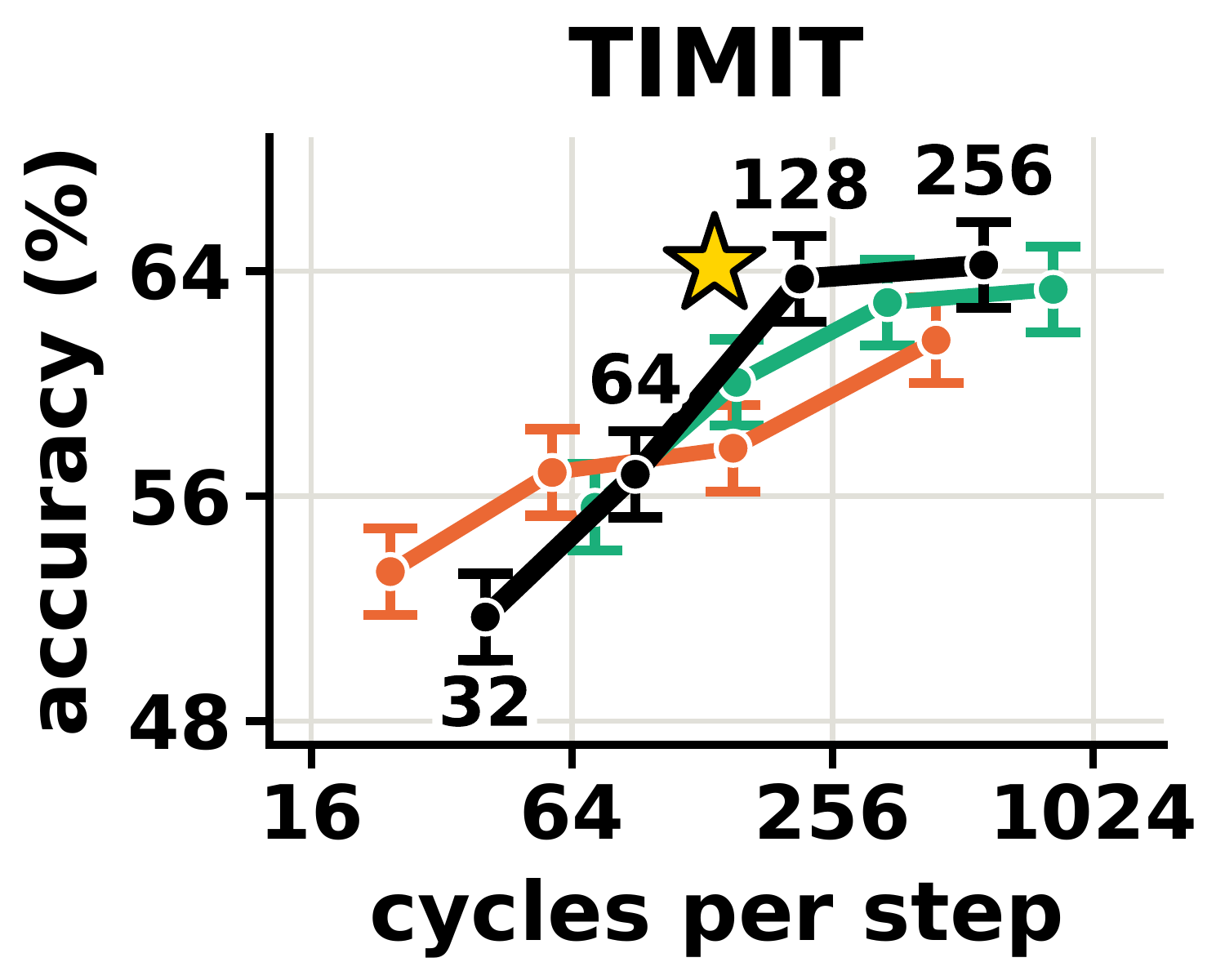}
  \Description{\small Three line charts, one per dataset, of the accuracy of the dendritic model against its cycles per step on the event-driven accelerator, with one line each for 4, 8, and 16 branches per neuron through 32 to 256 neurons per layer and an error bar on every point; a star beside one point marks the configuration used on the accelerators.}
  \caption{Accuracy of the \dmodel{} against its cycles per step. Lines are numbers of branches $K$. Points are numbers of neurons per layer $H$, labeled for $K = 8$ (black line). Accuracy is the best over 50 epochs on the test set for SHD, SSC and TIMIT. We use 3 seeds and report error bars. Cycles per step are for one stream, from \Cref{eq:cost} with \Cref{tab:configs,tab:activity}. Star: the configuration we deploy.}
  \label{fig:sweep}
  \vspace{-4mm}
\end{figure}

\emph{To choose the configuration of the \dmodel{} that each accelerator runs}, we train a diverse set of models %for 50 epochs 
with every combination of $K$ %$\in \{4, 8, 16\}$ 
dendritic branches per neuron and $H$ %$\in \{32, 64, 128, 256\}$ 
neurons per layer.~\Cref{fig:sweep}  %and we 
compares the accuracy of the various configurations across 3 seeds. %(\Cref{fig:sweep}).

%More branches help on SSC and TIMIT, but not on SHD. On SSC and TIMIT, 16 branches are more accurate than 8 at every $H$, by up to 3.2 points on SSC ($H = 256$) and 3.9 points on TIMIT ($H = 32$). On SHD, 8 branches match or beat 16 at every $H$. Our hardware implements $K = 8$: the branch tag has 3 bits, and the adder tree of the ordered reference sums 8 branch states. We therefore choose $H$ among the configurations with $K = 8$, by weighing their accuracy against their cycles per step (\Cref{eq:cost}). In the sweep, $H = 64$ reaches 85.3\% on SHD, 1.0 point below the most accurate configuration with $K = 8$ ($H = 256$), at one fifth of its cycles per step. On SSC, $H = 128$ is the most accurate configuration with $K = 8$ (69.3\%); doubling $H$ lowers the accuracy to 67.2\%. On TIMIT, the accuracy still rises with $H$, but $H = 256$ would gain 2.7 points for 2.7 times the cycles per step of $H = 128$. On every dataset, no other configuration with $K = 8$ is both more accurate and cheaper than the one we choose. %We then train the chosen configurations for 150 epochs (\Cref{sec:exp_setup}), which reach 86.44\% on SHD, 68.08\% on SSC, and 61.20\% on TIMIT.
Each line of \Cref{fig:sweep} fixes $K$ and grows $H$: the accuracy rises with the cycles per step until it flattens. The cycles grow with $H$ in the event loop and in the soma, and with $K$ in the soma only (\Cref{eq:cost}). We choose, for each dataset, the configuration at which the accuracy stops paying for the extra cycles. On SHD, 8 branches with 64 neurons reach 86.4\%; only the configurations with 256 neurons are more accurate, by at most 2.0 pp, %points, 
at 3.7$\times$ to 5$\times$ the cycles per step. On SSC, 8 branches with 128 neurons reach 71.3\%; 16 branches reach the same accuracy (71.4\%) at 1.3$\times$ the cycles. On TIMIT, 8 branches with 128 neurons reach 63.7\%, more than 16 branches with the same neurons (62.9\%) at 0.6$\times$  their cycles; 256 neurons would add 0.5 pp at 2.7$\times$ the cycles. %On every dataset, no configuration is both more accurate and cheaper than the chosen one, and the same branch count of 8 serves all three. 
 %We then train the chosen configurations for 150 epochs (\Cref{sec:exp_setup}).
\bem{These results show that 8 branches, with 64 neurons on SHD and 128 neurons on SSC and TIMIT, balance accuracy and cycles per step. They lie on the Pareto frontier of accuracy against cycles per step, since no configuration of the sweep is both more accurate and cheaper}.

% [X]: SHARP results to add once its proofs are run. Frame-based values alone:
% 1,010 mutants, 35 reference checks over 1.47 million values, longest proof 24.4 s.
\subsection{{\tt FP32} Bit Exactness of Accelerators}\label{sec:res_exactness}

{\em To verify that our accelerators compute exactly what the ordered reference computes}, we check them at three levels: the primitives, the kernel steps composed from the primitives, and complete runs on the board (\Cref{sec:verification}). %\rreva{waiting for full proofs to finish on dpal03..SHD done, waiting for SSC and TIMIT}
The checker proves every primitive equivalent to the reference. %(\Cref{tab:formal}). 
The longest proof takes 2{,}222\,s on one core, for the event affine of SSC with 828 events, against at most 24.4\,s for the frame-based primitives. The spike encoder is correct on every input, and the three exported models meet the conditions under which skipping the zero products leaves every sum unchanged. The controls show that the proofs are meaningful. The checker certifies none of the 1{,}763 mutants %that compute something else 
whose output differs from the reference (1{,}010 frame-based, 753 of \pname{}). Enumeration detects all 183 wrong mutants of the spike encoder. The C references of the frame-based primitives agree with the ordered reference in all 1{,}465{,}216 values compared, whereas two controls that only reorder the additions differ in 80\% to 89\% of them. No synthesis report contains a fused multiply-add. 
The proofs also cover one step of a layer. For the frame-based accelerators, the checker proves the step of every design, in at most 228.7\,s. In \pname{}, the proven blocks cover every {\tt FP32} operation of the kernel. % and have the same text in every design of a dataset. 
%Since their source code is identical for each dataset, one proof covers all datasets.
On the board, every accelerator is bit-exact over the complete test sets: %per design, 
we check that 62.0, 71.3, and 29.2 million %per-frame scores 
accelerator outputs on SHD, SSC, and TIMIT equal those of the ordered reference. \bem{These results %suggest 
show that the dynamics of dendritic neurons can be faithfully captured and mapped to FPGA primitives that are exact for every {\tt FP32} input, %therefore 
thus any speed and energy gain over the GPU cost no accuracy.} %, and that the same primitives serve both neuron models and every design point we build.}

\definecolor{speedGPUa}{HTML}{F4A3A3}
\definecolor{speedGPUb}{HTML}{B71C1C}
\definecolor{speedCMPa}{HTML}{D1B3E8}
\definecolor{speedCMPb}{HTML}{6A1B9A}
\definecolor{speedAMDEa}{HTML}{D7B899}
\definecolor{speedAMDEb}{HTML}{6D4C41}
\definecolor{speedAMDa}{HTML}{FFD166}
\definecolor{speedAMDb}{HTML}{E07B00}
\definecolor{speedFRAMEa}{HTML}{8FD18F}
\definecolor{speedFRAMEb}{HTML}{0B6B2B}
\definecolor{speedSHARPa}{HTML}{8EC5F0}
\definecolor{speedSHARPb}{HTML}{0B3D91}
\newcommand{\speedkey}[1]{\tikz[baseline=-0.6ex]\fill[#1] (0,-0.75ex) rectangle (1.6em,0.75ex);}
\newcommand{\speedcolor}[1]{\ifcase#1\or speedGPUa\or speedGPUb\or speedCMPa\or speedCMPb\or speedAMDEa\or speedAMDEb\or speedAMDa\or speedAMDb\or speedFRAMEa\or speedFRAMEb\or speedSHARPa\or speedSHARPb\fi}
\newcommand{\speedfont}{\small}
\newlength{\speedgap}\setlength{\speedgap}{6pt}% between two charts
\newlength{\speedw}% width of a chart: three charts and two gaps fill the column
\newlength{\speedrow}\setlength{\speedrow}{6.9pt}% height of a bar's row
\newlength{\speedlab}\newlength{\speeddig}
% \speedchart{v1/l1, ..., v12/l12}: one chart, the bars top to bottom in the
% order of the legend; v is the value, l its label ({,} for a thousands
% separator). Every bar starts at zero; the scale is the largest at which every
% label fits after its bar. The last two bars (SHARP) have bold labels.
\newcommand{\speedchart}[1]{%
  % Measured outside the picture: TikZ sets text there in \nullfont.
  \settoheight{\speeddig}{\speedfont 0}%
  \gdef\speedscale{16000}%
  \foreach \val/\lab [count=\row] in {#1} {%
    \settowidth{\speedlab}{\speedfont\ifnum\row>10 \bfseries\fi\lab}%
    \pgfmathsetmacro{\speedfit}{min(\speedscale, (\speedw - \speedlab - 1.5pt)/\val)}%
    \global\let\speedscale\speedfit
  }%
  \begin{tikzpicture}
    \useasboundingbox (0,0) rectangle (\speedw,-12\speedrow);
    \foreach \val/\lab [count=\row] in {#1} {%
      \edef\speedc{\speedcolor{\row}}%
      \pgfmathsetmacro{\speedx}{\val*\speedscale}%
      \fill[fill=\speedc] (0,-\row\speedrow+0.13\speedrow) rectangle (\speedx pt,-\row\speedrow+0.87\speedrow);
      \node[anchor=base west, inner sep=0pt, font=\speedfont\ifnum\row>10 \bfseries\fi]
        at (\speedx pt+1.5pt,-\row\speedrow+0.5\speedrow-0.5\speeddig) {\lab};
    }%
    \foreach \sep in {2,4,6,8,10} {\draw[line width=0.4pt] (0,-\sep\speedrow) -- (\speedw,-\sep\speedrow);}
    \draw[line width=0.6pt] (0,0) -- (0,-12\speedrow);
  \end{tikzpicture}}
\begin{figure}
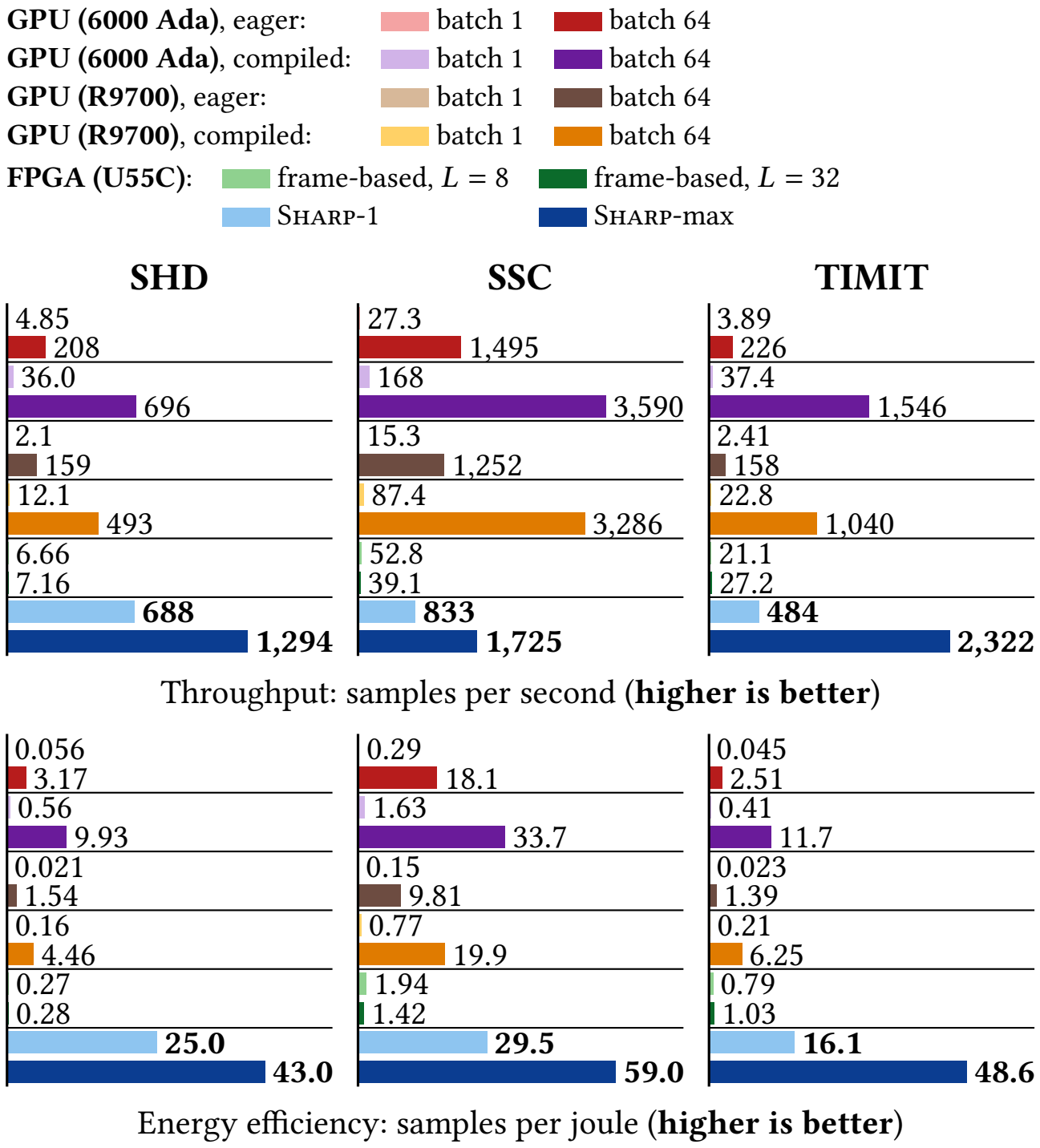

  \setlength{\speedw}{\dimexpr(\columnwidth - 2\speedgap)/3\relax}%
  \Description{Six horizontal bar charts in two rows and three columns, for SHD, SSC, and TIMIT. Every bar starts at zero and ends with its value. The top row shows the throughput of the dendritic model in samples per second, the bottom row the samples per joule. Each chart has twelve bars, top to bottom: the NVIDIA RTX 6000 Ada GPU in eager PyTorch at batch 1 and 64 in light and dark red; the same GPU with torch.compile and CUDA graphs at batch 1 and 64 in light and dark purple; the AMD Radeon AI PRO R9700 GPU in eager PyTorch at batch 1 and 64 in light and dark brown; the same AMD GPU with torch.compile and HIP graphs at batch 1 and 64 in light and dark orange; the frame-based accelerators on the FPGA with 8 and 32 lanes in light and dark green; and SHARP on the FPGA with one compute unit and with the most units in light and dark blue. SHARP with the most units has the longest bar in both rows on every dataset, except the throughput on SSC, where both compiled GPUs at batch 64 exceed it.}
  \begin{minipage}[c]{\columnwidth}
    {\footnotesize
    \begin{tabular}{@{}l@{\quad}l@{\quad}l@{}}
      \textbf{GPU (6000 Ada)}, eager: &
        \speedkey{speedGPUa}~batch 1 & \speedkey{speedGPUb}~batch 64 \\[1pt]
      \textbf{GPU (6000 Ada)}, compiled: &
        \speedkey{speedCMPa}~batch 1 & \speedkey{speedCMPb}~batch 64 \\[1pt]
      \textbf{GPU (R9700)}, eager: &
        \speedkey{speedAMDEa}~batch 1 & \speedkey{speedAMDEb}~batch 64 \\[1pt]
      \textbf{GPU (R9700)}, compiled: &
        \speedkey{speedAMDa}~batch 1 & \speedkey{speedAMDb}~batch 64 \\
    \end{tabular}\par\vspace{1pt}
    \begin{tabular}{@{}l@{\quad}l@{\quad}l@{}}
      \textbf{FPGA (U55C)}: &
        \speedkey{speedFRAMEa}~frame-based, $L = 8$ & \speedkey{speedFRAMEb}~frame-based, $L = 32$ \\[1pt]
      & \speedkey{speedSHARPa}~\pname{}-1 & \speedkey{speedSHARPb}~\pname{}-max \\
    \end{tabular}}\par\vspace{4pt}
    \setlength{\tabcolsep}{0.5\speedgap}
    \begin{tabular}{@{}ccc@{}}
      \textbf{SHD} & \textbf{SSC} & \textbf{TIMIT} \\
      \speedchart{4.85077/4.85, 207.957/208, 36.0406/36.0, 695.84/696, 2.1/2.1, 159.3/159, 12.0755/12.1, 493.2/493, 6.66288/6.66, 7.16259/7.16, 687.727/688, 1294.42/1{,}294} &
      \speedchart{27.308/27.3, 1495/1{,}495, 167.692/168, 3590/3{,}590, 15.3/15.3, 1252/1{,}252, 87.4/87.4, 3286/3{,}286, 52.7656/52.8, 39.0532/39.1, 833.407/833, 1725.28/1{,}725} &
      \speedchart{3.89024/3.89, 226.361/226, 37.4248/37.4, 1546.19/1{,}546, 2.41/2.41, 158.4/158, 22.8/22.8, 1040.1/1{,}040, 21.0835/21.1, 27.2412/27.2, 483.975/484, 2322.33/2{,}322} \\
      \multicolumn{3}{c}{\small Throughput: samples per second (\textbf{higher is better})} \\[4pt]
      \speedchart{0.0558318/0.056, 3.16957/3.17, 0.555624/0.56, 9.92917/9.93, 0.0206135/0.021, 1.53792/1.54, 0.158798/0.16, 4.45707/4.46, 0.26957/0.27, 0.284666/0.28, 25.0199/25.0, 42.9828/43.0} &
      \speedchart{0.292155/0.29, 18.1261/18.1, 1.6321/1.63, 33.7/33.7, 0.147187/0.15, 9.81282/9.81, 0.765126/0.77, 19.9207/19.9, 1.94273/1.94, 1.41901/1.42, 29.5134/29.5, 59.0077/59.0} &
      \speedchart{0.0445682/0.045, 2.505/2.51, 0.407777/0.41, 11.7257/11.7, 0.0229566/0.023, 1.38775/1.39, 0.206587/0.21, 6.24709/6.25, 0.7897/0.79, 1.03484/1.03, 16.0693/16.1, 48.6205/48.6} \\
      \multicolumn{3}{c}{\small Energy efficiency: samples per joule (\textbf{higher is better})} \\
    \end{tabular}
  \end{minipage}
  \vspace{-4mm}
    %\caption{Throughput and Energy Efficiency of the \dmodel{} on the complete test sets. Every bar starts at zero and ends with its value, and the bars follow the legend from top to bottom. The frame-based accelerators and \pname{} run on the same FPGA. Compiled GPU runs use torch.compile and graphs of the whole forward (CUDA graphs on the RTX 6000 Ada, HIP graphs with ROCm 7.2 on the AMD Radeon AI PRO R9700). The eager R9700 runs at batch 1 use the first 500 samples of each test set.}
    \caption{Throughput and Energy Efficiency of the \dmodel{} on the complete test sets. Every bar starts at zero and ends with its value, and the bars follow the legend from top to bottom. The frame-based accelerators and \pname{} run on the same FPGA.}
    \label{fig:speed}
 \vspace{-5mm}
\end{figure}

\subsection{Speed and Energy vs GPU}\label{sec:res_speed}

% \emph{To measure how fast %much time 
% and energy-efficient %are 
% our two accelerators are with respect to the GPU}, we compare \pname{} with the frame-based accelerators and with the GPU on the inference of the \dmodel{} on the complete test sets of the datasets of \Cref{sec:exp_setup} (\Cref{fig:speed}, \Cref{tab:speed}). 
{\em In this experiment, we measure how fast and energy-efficient $\pname$ accelerator is with respect to the frame-based accelerator and GPU-based inference} while using \dmodel{}, using the complete test sets of the datasets of \Cref{sec:exp_setup} (\Cref{fig:speed}). %, \Cref{tab:speed}).
To measure the gain of event-driven processing, %on the same FPGA, 
we first compare \pname{}-1 with the frame-based accelerator at %the same 
$L = 32$, which runs the same model with the %same 
{\tt FP32} operations. \pname{}-1 processes 96$\times$, 21$\times$, and 18$\times$ more samples per second and uses 88$\times$, 21$\times$, and 16$\times$ less energy per sample, on SHD, SSC, and TIMIT, respectively. With $L = 8$, the frame-based accelerator is faster on SSC and slower on SHD and TIMIT. %, so 
\pname{}-1 gains at least 16$\times$ in throughput and 15$\times$ in energy over the faster frame-based design of each dataset.

To raise the throughput further, % beyond one compute unit, 
\pname{}-max runs several units simultaneously on the card. %Three units process 1.9 times more samples per second than one on SHD, %, although their clock after place and route drops from 300 to 207\,MHz
Against one unit, three units raise the throughput by 1.9$\times$ on SHD,
%and 2.1 times more on SSC. 
and by 2.1$\times$ on SSC.
Five units on TIMIT %which keep the parameters on chip between launches (\Cref{tab:configs}), 
%process 4.8 times more. 
raise throughput by 4.8$\times$. %The power of the card grows by at most 1.6 times, on TIMIT, so the energy per sample falls by 1.7, 2.0, and 3.0 times on SHD, SSC, and TIMIT.
The power consumption of the FPGA %of the card 
grows by only 1.1$\times$, 1.04$\times$, and 1.6$\times$ on SHD, SSC, and TIMIT, less than the throughput, so the energy per sample decreases by 1.7$\times$, 2.0$\times$, and 3.0$\times$, respectively.
When comparing against GPUs, compiling raises the throughput of the RTX 6000 Ada by 2.4$\times$ to 9.6$\times$, and it is faster than the R9700 in every setting, so we compare \pname{} with the compiled RTX 6000 Ada.
At batch 1, \pname{}-1 processes 19$\times$, 5.0$\times$, and 13$\times$ more samples per second and uses 45$\times$, 18$\times$, and 39$\times$ less energy per sample on SHD, SSC, and TIMIT. With one unit, over 90\% of the FPGA power is the static power of the card, so \pname{} saves energy mainly by finishing sooner.
At batch 64, \pname{}-max remains 1.9$\times$ and 1.5$\times$ faster on SHD and TIMIT. On SSC, whose samples have the fewest steps (100), both compiled GPUs overtake it, with 3{,}590 and 3{,}286 against 1{,}725 samples per second, yet \pname{}-max is still more energy efficient than both.
\bem{These results %show 
suggest that an SNN accelerator %outperforms a GPU only 
can outperform a GPU when it exploits the sparse activity of the network: %with the same arithmetic on the same FPGA, 
the frame-based accelerators fall behind the GPU at batch 64, %whereas \pname{} surpasses it.}
whereas \pname{} uses less energy on every dataset.}

\def\rowsep{\noalign{{\color{black!22}\hrule height 0.3pt}\vskip-0.3pt}}

\begin{table}%[t]
  \caption{Trained parameters and test accuracy (\%) of the \dmodel{} and the \pmodel{} with $H$ neurons per layer. $^\ast$: the \pmodel{} that the accelerators run. Every model is trained with a learning rate of 0.001.}
  \label{tab:params}
  \footnotesize
  \setlength{\tabcolsep}{4pt}
  \vspace{-2mm}
  \begin{tabular}{lrrrrrr}
    \toprule
    & \multicolumn{2}{c}{SHD} & \multicolumn{2}{c}{SSC} & \multicolumn{2}{c}{TIMIT} \\
    \cmidrule(lr){2-3} \cmidrule(lr){4-5} \cmidrule(lr){6-7}
    Model & Param. & Acc. & Param. & Acc. & Param. & Acc. \\
    \midrule
    \dmodel{}, $H = 64$ & 52.1k & 86.4\phantom{$^\ast$} & -- & --\phantom{$^\ast$} & -- & --\phantom{$^\ast$} \\
    \dmodel{}, $H = 128$ & -- & --\phantom{$^\ast$} & 228.4k & 71.3\phantom{$^\ast$} & 65.1k & 63.7\phantom{$^\ast$} \\
    \midrule
    \pmodel{}, $H = 64$ & 50.3k & 77.7$^\ast$ & 102.4k & 50.9\phantom{$^\ast$} & 21.2k & 46.6\phantom{$^\ast$} \\
    \pmodel{}, $H = 128$ & 108.7k & 80.7\phantom{$^\ast$} & 221.2k & 56.5$^\ast$ & 58.7k & 41.8$^\ast$ \\
    \pmodel{}, $H = 256$ & 250.1k & 83.1\phantom{$^\ast$} & 507.9k & 60.3\phantom{$^\ast$} & 182.8k & 44.5\phantom{$^\ast$} \\
    \pmodel{}, $H = 512$ & 631.3k & 79.3\phantom{$^\ast$} & 1.28M & 63.8\phantom{$^\ast$} & 627.8k & 44.1\phantom{$^\ast$} \\
    \bottomrule
  \end{tabular}
  \vspace{-6mm}
\end{table}

\begin{figure*}
  \centering
  \resizebox{0.85\textwidth}{!}{% Generated by scripts/paper_tradeoff_grid.py from
% experiments/paper_tables/combined/results_table_p32_added.json; do not edit by hand.
% Wrapped by figures/fig_tradeoff.tex.
\begin{tikzpicture}[font=\small,
  cell/.style={draw=black, line width=0.5pt, minimum width=2.30cm, minimum height=1.15cm, align=center, inner sep=1pt},
  move/.style={-{Stealth[length=2.2mm]}, line width=0.8pt},
  note/.style={font=\footnotesize, align=center, inner sep=1pt}]
\node[anchor=east, align=right] at (-0.15,0.00) {\textcolor{purple}{\bf \large \pmodel{}}};
\node[anchor=east, align=right] at (-0.15,-2.15) {\textcolor{purple}{\large\bf \dmodel{}}};
\node[cell, fill={rgb,255:red,230;green,185;blue,161}] (shd00) at (1.15,0.00) {\textbf{\large 77.7\%}\\[1pt]1.16 samples/J};
\node[cell, fill={rgb,255:red,176;green,212;blue,177}] (shd01) at (4.70,0.00) {\textbf{\large 77.7\%}\\[1pt]40.4 samples/J};
\node[cell, fill={rgb,255:red,212;green,153;blue,155}] (shd10) at (1.15,-2.15) {\textbf{\large 86.4\%}\\[1pt]0.28 samples/J};
\node[cell, fill={rgb,255:red,191;green,212;blue,175}, draw={rgb,255:red,31;green,95;blue,176}, line width=2.2pt] (shd11) at (4.70,-2.15) {\textbf{\large 86.4\%}\\[1pt]25.0 samples/J};
\node[note, anchor=south] at (1.15,0.82) {\Large frame-based\\ \Large$L = 32$};
\node[note, anchor=south] at (4.70,0.82) {\Large \pname{}-1};
\node[anchor=south, font=\bfseries] at (2.92,1.57) {SHD};
\draw[move] (shd00.east) -- node[note, above] {\textcolor[RGB]{0, 0, 255}{\Large \bf $\times$35}} (shd01.west);
\draw[move] (shd10.east) -- node[note, above] {\textcolor[RGB]{0, 0, 255}{\Large \bf $\times$88}} (shd11.west);
\draw[move] (shd00.south) -- node[note, left] {\textcolor[RGB]{0, 0, 255}{\Large \bf $\div$4.1}} (shd10.north);
\draw[move] (shd01.south) -- node[note, right] {\textcolor[RGB]{0, 0, 255}{\Large \bf $\div$1.6}} (shd11.north);
\node[note, font=\footnotesize\bfseries] at (2.92,-1.07) {\textcolor[RGB]{0, 128, 0}{\LARGE\bf +8.7 pp}};
\node[note, anchor=north] at (2.92,-2.92) {\textcolor{blue}{\small\bf  most accurate point model: 83.1\% (256 neurons)}};
\node[cell, fill={rgb,255:red,239;green,213;blue,168}] (ssc00) at (8.00,0.00) {\textbf{\large 56.5\%}\\[1pt]5.02 samples/J};
\node[cell, fill={rgb,255:red,170;green,212;blue,178}] (ssc01) at (11.55,0.00) {\textbf{\large 56.5\%}\\[1pt]50.4 samples/J};
\node[cell, fill={rgb,255:red,232;green,189;blue,162}] (ssc10) at (8.00,-2.15) {\textbf{\large 71.3\%}\\[1pt]1.42 samples/J};
\node[cell, fill={rgb,255:red,186;green,212;blue,176}, draw={rgb,255:red,31;green,95;blue,176}, line width=2.2pt] (ssc11) at (11.55,-2.15) {\textbf{\large 71.3\%}\\[1pt]29.5 samples/J};
\node[note, anchor=south] at (8.00,0.82) {\Large frame-based\\ \Large $L = 32$};
\node[note, anchor=south] at (11.55,0.82) {\Large \pname{}-1};
\node[anchor=south, font=\bfseries] at (9.78,1.57) {SSC};
\draw[move] (ssc00.east) -- node[note, above] {\textcolor[RGB]{0, 0, 255}{\LARGE \bf $\times$10}} (ssc01.west);
\draw[move] (ssc10.east) -- node[note, above] {\textcolor[RGB]{0, 0, 255}{\LARGE \bf $\times$21}} (ssc11.west);
\draw[move] (ssc00.south) -- node[note, left] {\textcolor[RGB]{0, 0, 255}{\LARGE \bf $\div$3.5}} (ssc10.north);
\draw[move] (ssc01.south) -- node[note, right] {\textcolor[RGB]{0, 0, 255}{\LARGE \bf $\div$1.7}} (ssc11.north);
\node[note, font=\footnotesize\bfseries] at (9.78,-1.07) {\textcolor[RGB]{0, 128, 0}{\LARGE\bf +14.8 pp}};
\node[note, anchor=north] at (9.78,-2.92) {\textcolor[RGB]{128, 0, 0}{\small\bf most accurate point model: 63.8\% (512 neurons)}};
\node[cell, fill={rgb,255:red,239;green,203;blue,165}] (timit00) at (14.85,0.00) {\textbf{\large 41.8\%}\\[1pt]2.58 samples/J};
\node[cell, fill={rgb,255:red,184;green,212;blue,176}] (timit01) at (18.40,0.00) {\textbf{\large 41.8\%}\\[1pt]31.6 samples/J};
\node[cell, fill={rgb,255:red,228;green,182;blue,161}] (timit10) at (14.85,-2.15) {\textbf{\large 63.7\%}\\[1pt]1.03 samples/J};
\node[cell, fill={rgb,255:red,204;green,212;blue,173}, draw={rgb,255:red,31;green,95;blue,176}, line width=2.2pt] (timit11) at (18.40,-2.15) {\textbf{\large 63.7\%}\\[1pt]16.1 samples/J};
\node[note, anchor=south] at (14.85,0.82) {\Large frame-based\\ \Large $L = 32$};
\node[note, anchor=south] at (18.40,0.82) {\Large \pname{}-1};
\node[anchor=south, font=\bfseries] at (16.62,1.57) {TIMIT};
\draw[move] (timit00.east) -- node[note, above] {\textcolor[RGB]{0, 0, 255}{\LARGE \bf $\times$12}} (timit01.west);
\draw[move] (timit10.east) -- node[note, above] {\textcolor[RGB]{0, 0, 255}{\LARGE \bf $\times$16}} (timit11.west);
\draw[move] (timit00.south) -- node[note, left] {\textcolor[RGB]{0, 0, 255}{\LARGE \bf $\div$2.5}} (timit10.north);
\draw[move] (timit01.south) -- node[note, right] {\textcolor[RGB]{0, 0, 255}{\LARGE \bf $\div$2.0}} (timit11.north);
\node[note, font=\footnotesize\bfseries] at (16.62,-1.07) {\textcolor[RGB]{0, 128, 0}{\LARGE\bf+21.9 pp}};
\node[note, anchor=north] at (16.62,-2.92) {\textcolor[RGB]{102, 0, 204}{\small \bf most accurate point model: 46.6\% (64 neurons)}};
\end{tikzpicture}}
  \Description{Three two-by-two grids, one each for SHD, SSC, and TIMIT. In each grid, the rows are the point and the dendritic model and the columns the frame-based accelerator with 32 lanes and SHARP with one compute unit. Each cell shows the accuracy and the samples per joule and is colored from green for many samples per joule to red for few. Arrows from left to right give the factor by which SHARP multiplies the samples per joule, arrows from top to bottom the factor by which the dendrites divide it, and the center of each grid the gain in accuracy of the dendrites. The bottom-right cell, the dendritic model on SHARP, is framed in blue: it is the most accurate cell and one of the two green ones. Below each grid, the accuracy of the most accurate point model of any width.}
  %\caption{The four combinations of model and accelerator on the FPGA, on the complete test sets: the frame-based accelerator with $L = 32$ and \pname{}-1 have the same number of lanes. Each cell gives the accuracy, which is same on every design %of a model 
  %since every design is bit-exact. The samples/joule, the inverse of the energy per sample, which also sets the color of the cell on a logarithmic scale from green (many) to red (few). Horizontal arrows show the factor by which \pname{} multiplies the samples/joule, and vertical arrows the factor by which the dendrites divide it; the center of each grid gives the gain in accuracy of the dendrites. Below each grid, the most accurate \pmodel{} of any width that we trained.}
  \vspace{-4mm}
  \caption{
  On the FPGA, \pname{}-1 raises the samples per joule over the frame-based accelerator ($L = 32$) by 10--35$\times$ for the \pmodel{} and by 16--88$\times$ for the \dmodel{}.
Dendrites cost 2.5--4.1$\times$ the energy on the frame-based accelerator, but only 1.6--2.0$\times$ on \pname{}.
Dendrites add 8.7 to 21.9 accuracy points.
No \pmodel{} of any width reaches the accuracy of the \dmodel{}.
  }
  \label{fig:tradeoff}
\end{figure*}
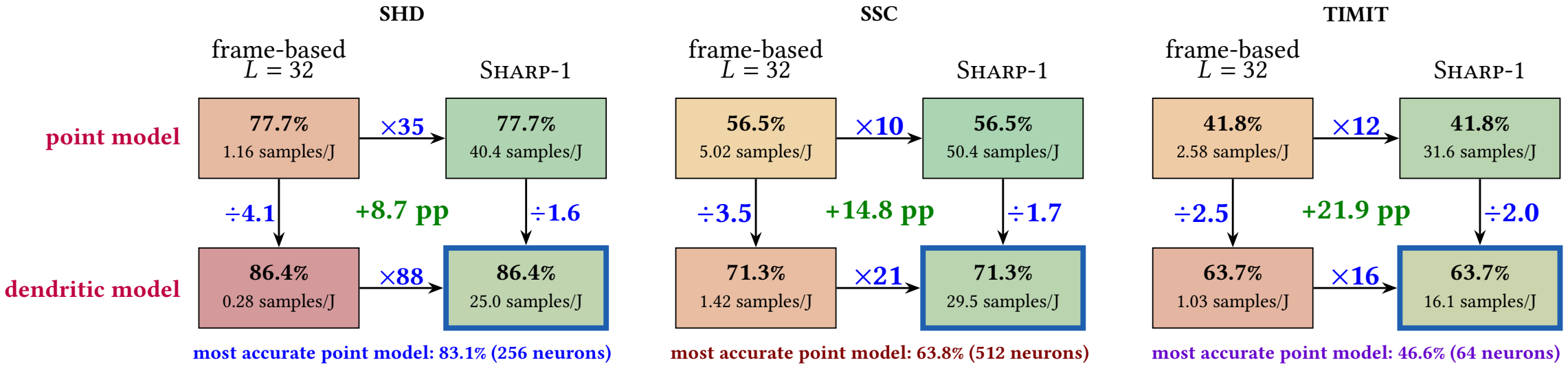

\subsection{Dendritic Accuracy and Event Efficiency}%Accuracy from Dendrites, Efficiency from Events}
\label{sec:res_tradeoff}

\emph{To test if dendrites and event-driven processing together give a better trade-off between accuracy and energy than either alone}, we run both models on the frame-based accelerator and on \pname{}-1 %, both 
with $L = 32$ (\Cref{fig:tradeoff}). Since every design is bit-exact, the accelerator changes %only 
the energy per sample, and the model changes %both 
accuracy and energy.

Event-driven processing lowers the energy per sample by up to $35\times$ (geomean: $16\times$) for the \pmodel{} and by up to $88\times$ (geomean: $31\times$) for the \dmodel{}. The dendrites raise the accuracy by {\em up to} 21.9 %percentage points 
pp ({\em average} 15.1 pp), with the same number of neurons and at most 11\% more parameters (\Cref{tab:params}). A wider \pmodel{} does not close this gap: at best, it reaches 83.1\% on SHD and 63.8\% on SSC with $4.8\times$ and $5.6\times$ the parameters of the \dmodel{}, against 86.4\% and 71.3\% accuracy. The dendrites raise the energy per sample by up to $4.1\times$ (geomean: $3.3\times$) on the frame-based accelerator, but only by up to $2.0\times$ (geomean: $1.8\times$) on \pname{}, where an event costs one MAC %multiply-accumulate 
per neuron %whatever 
irrespective of the number of branches. %(\Cref{sec:sharp}). 
This remaining cost is the soma term of \Cref{eq:cost}. The soma updates the $K = 8$ branch states of each neuron once per step.
The \dmodel{} on \pname{} is therefore more accurate than the \pmodel{} on the frame-based accelerator, at up to $22\times$ (geomean: $9.2\times$) less energy per sample. %only the \pmodel{} on \pname{} uses less energy than the \dmodel{} on \pname{}, by up to $2.0\times$ (geomean: $1.8\times$), %at {\em up to} 21.9 fewer pp %percentage points 
%({\em average} 15.1 pp). 
%but is less accurate.
\bem{Dendrites and event-driven hardware are complementary: dendrites give accuracy that wider point models do not reach, and events keep its energy cost low.}

\begin{table*}[t]
  \caption{\small \pname{} against published accelerators of spiking networks and, on TIMIT, the LSTM accelerator ESE, on the metrics that each of them reports. Throughput at a clock of \pname{} scales each throughput linearly with the clock, and the scope of the power differs between designs (footnote); n/r: not reported; n/a: not applicable. 
  %\rreva{i'll put refs soon}\dpal{Do not put -1 or -max. Just 1 and max would suffice in $\pname$}.
  }
  \vspace{-2mm}
  \label{tab:baselines}
  \small
  \setlength{\tabcolsep}{3pt}
  \def\two#1#2{\begin{tabular}[c]{@{}c@{}}#1\\#2\end{tabular}}%
  % thin gray line between rows, drawn over the padding of the rows: adds no height
  \def\rowsep{\noalign{{\color{black!22}\hrule height 0.3pt}\vskip-0.3pt}}%
  % entries that are not reported or not applicable in gray
  \def\nr{{\color{black!85}n/r}}
  \def\na{{\color{black!85}n/a}}%
  \centering
  \resizebox{0.8\textwidth}{!}{
  % wider gaps between the datasets (SHD | SSC | TIMIT)
  \begin{tabular}{@{}l cccccc@{\hspace{3\tabcolsep}}ccc@{\hspace{3\tabcolsep}}cccc@{}}
    \toprule
    & \multicolumn{6}{c}{\textbf{SHD}} & \multicolumn{3}{c}{\textbf{SSC}} & \multicolumn{4}{c}{\textbf{TIMIT} (per frame)} \\
    \cmidrule(lr){2-7} \cmidrule(lr){8-10} \cmidrule(lr){11-14}
    & Spiker+ & FeNN-DMA & Chen & Zhao & \multicolumn{2}{c}{\textbf{\pname{}}} & Zhao & \multicolumn{2}{c}{\textbf{\pname{}}} & TrueNorth & ESE & \multicolumn{2}{c}{\textbf{\pname{}}} \\
    & \cite{carpegna} & \cite{fenn-dma} & \cite{chen} & \cite{zhao2025axonal} & \textbf{1} & \textbf{max} & \cite{zhao2025axonal} & \textbf{1} & \textbf{max} & %\cite{esser2016truenorth} 
    \cite{akopyan2015truenorth} & \cite{han2017ese} & \textbf{1} & \textbf{max} \\
    \midrule
    Platform          & XA7Z020 & KV260 & PYNQ-Z2 & VCU128 & U55C & U55C & VCU128 & U55C & U55C & ASIC & KU060 & U55C & U55C \\ \rowsep
    Clock (MHz)       & 100 & 175 & 125 & \nr & 300 & 207 & \nr & 294 & 287 & \na & 200 & 291 & 276 \\ \rowsep
    Data format       & 6/5/8-bit & 16-bit & 8/16-bit & Q10.21 & \textbf{\tt FP32} & \textbf{\tt FP32} & Q10.21 & \textbf{\tt FP32} & \textbf{\tt FP32} & ternary & 12/16-bit & \textbf{\tt FP32} & \textbf{\tt FP32} \\ \rowsep
    Neuron model      & \two{2nd-ord.}{LIF} & LIF & LIF & LIF & \two{dendr.}{LIF} & \two{dendr.}{LIF} & LIF & \two{dendr.}{LIF} & \two{dendr.}{LIF} & binary & \two{LSTM}{cell} & \two{dendr.}{LIF} & \two{dendr.}{LIF} \\ \rowsep
    Hidden neurons    & 200 & 256 & 512 & 768 & 64 & 64\textsuperscript{g} & 1{,}536 & 256 & 256\textsuperscript{g} & \nr & 2{,}048 & 256 & 256\textsuperscript{g} \\ \rowsep
    Hidden layers     & 1 rec. & \two{1 rec.,}{delays} & \two{2 FF,}{delays} & \two{3 FF,}{delays} & 1 rec. & 1 rec. & \two{3 FF,}{delays} & \two{1 bidir.}{rec.} & \two{1 bidir.}{rec.} & CNN & 2 LSTM & \two{1 bidir.}{rec.} & \two{1 bidir.}{rec.} \\
    \midrule
    Accuracy (\%)     & 72.99 & 90.32 & 93.4 & 94.6\textsuperscript{a} & 86.44 & 86.44 & 65.6\textsuperscript{a} & 71.3 & 71.3 & 71.17\textsuperscript{b} & PER 20.7\textsuperscript{c} & 63.7\textsuperscript{d} & 63.7\textsuperscript{d} \\ \rowsep
    Throughput (1/s)  & 1{,}852\textsuperscript{e} & 99\textsuperscript{e} & 104 & \nr & 688 & 1{,}294 & \nr & 833 & 1{,}725 & 2{,}107 & $\approx$158k\textsuperscript{f} & 48.4k & 232k \\
    \quad at \pname{}-1 clock   & 5{,}556 & 170 & 250 & \nr & 688 & 1{,}875 & \nr & 833 & 1{,}767 & \na & $\approx$230k & 48.4k & \na \\
    \quad at \pname{}-max clock & 3{,}834 & 117 & 172 & \nr & 475 & 1{,}294 & \nr & 813 & 1{,}725 & \na & $\approx$218k & 45.9k & 232k \\ \rowsep
    Dynamic power (W) & \nr & 0.53 & 0.282 & \nr & 0.27 & 2.07 & \nr & 1.22 & 2.12 & \nr & \nr & 2.43 & 25.4 \\ \rowsep
    Total power (W)   & 0.43 & \nr & 1.71 & 10.24 & 27.5 & 30.1 & 10.24 & 28.2 & 29.2 & 0.166 & 41 & 30.1 & 47.8 \\ \rowsep
    Samples / dynamic J & \nr & 187 & 370 & \nr & 2{,}547 & 626 & \nr & 682 & 814 & \nr & \nr & 19{,}884 & 9{,}131 \\
    \bottomrule
  \end{tabular}
  }
  \par\smallskip
  \parbox{\textwidth}{\scriptsize \textsuperscript{a}~On 500 test samples. \textsuperscript{b}~39 classes, from a window of 16 frames. \textsuperscript{c}~Phone error rate after decoding, from the software model. \textsuperscript{d}~Frame accuracy, 61 classes. \textsuperscript{e}~Derived as one over the latency. \textsuperscript{f}~Derived from 82.7\,\textmu s per layer for 32 channels at once, assuming all 32 channels busy. \textsuperscript{g}~Neurons of the network; \pname{}-max runs it on three compute units on SHD and SSC and five on TIMIT, each on its own samples. Dynamic power: tool estimate (FeNN-DMA); average power of the processor (Chen et al.); power of the card under load minus its idle power (\pname{}). Total power: overall power of the accelerator (Spiker+); system on chip (Chen et al.); FPGA and HBM rails (Zhao et al.); power of the chip, estimated from leakage and activity (TrueNorth); host at the wall socket with the loaded card minus the idle host (ESE). % power of the whole card under load (\pname{}). %Including baseline static dissipation of the whole U55C card (27.5, 28.2, and 47.8\,W), \pname{} processes 25.0 and 29.5 samples and 4{,}862 frames per total joule (\Cref{tab:speed}).}
  }
  \vspace{-2mm}
\end{table*}

\subsection{Comparing \pname{} to Baseline Accelerators}\label{sec:res_published}

To position \pname{} among state-of-the-art %published 
accelerators,~\Cref{tab:baselines} %\rreva{ref} 
compares \pname{} and \pname{}-max against %state-of-the-art 
baselines defined in \Cref{sec:exp_setup}. Because architectures, precisions, and power measurement boundaries differ across works, the table explicitly documents each design's scope. \textbf{\pname{} is the only design operating in native {\tt FP32}}, %Fixed-point quantization reduces accuracy by 2.5\% in Spiker+ and 1.3\% in Chen et al. \rreva{i'll put refs for these statements}, whereas \pname{} preserves its software model accuracy bit-for-bit (\Cref{sec:res_exactness}). 
%whereas 
Fixed-point quantization incurs a 2.5\% drop in Spiker+~\cite{carpegna} and 1.3\% in Chen et al.~\cite{chen}. %.\rreva{put refs here}.
On SHD, \pname{} achieves 86.44\% with a compact 64-neuron layer, outperforming Spiker+ (72.99\%, 200 neurons), while trailing FeNN-DMA (90.32\%, 256 neurons) and Chen et al.\ (93.4\%, 512 neurons), which employ larger layers and learned synaptic delays. Zhao et al.\ report 94.6\% using learned axonal delays on a 500-sample test subset. On SSC, \pname{} reaches 71.3\% %across the full test set, 
compared to 65.6\% of %reported by 
Zhao et al.\ (on 500 samples) with a $6\times$ larger network.

In terms of %raw 
throughput on SHD, \pname{}-1 processes 688 samples/s, outperforming Chen et al.\ and FeNN-DMA by $6.6\times$ and $6.9\times$ ($2.8\times$ and $4.0\times$ at an identical 300\,MHz clock). While Spiker+ achieves $2.7\times$ higher throughput by relying on a heavily quantized 5/6-bit model, it does so at the expense of accuracy (13.45 pp lower than ours). On SSC, \pname{}-1 processes 833 samples/s, while Zhao et al.\ do not report their throughput. On TIMIT, \pname{}-1 processes 48.4k frames/s, $23\times$ more than TrueNorth.
When evaluating energy efficiency, \pname{}-1 balances this performance by delivering 2{,}547 samples per dynamic joule—a $6.9\times$ and $13.6\times$ advantage over Chen et al.\ and FeNN-DMA, respectively. Scaling to multiple compute units in \pname{}-max further amplifies throughput across tasks: it reaches 1{,}294 samples/s on SHD, 1{,}725 samples/s on SSC, and 232k frames/s on TIMIT ($110\times$ over TrueNorth and $1.5\times$ over ESE), while %total 
dynamic samples per joule are 626, 814, and 9{,}131 frames. %/J.

%Crucially, when normalized per neuron, \pname{} outperforms all published baselines across all three benchmarks. On SHD, \pname{}-1 delivers 10.8 samples/s per neuron (and 20.2 in \pname{}-max), outperforming Spiker+ (9.3), FeNN-DMA (0.4), and Chen et al.\ (0.2), while capturing substantially higher accuracy per neuron ($1.35\%$ vs.\ $0.12$--$0.37\%$). On SSC, \pname{} achieves $0.265\%$ accuracy per neuron compared to $0.043\%$ for Zhao et al.\ ($6.2\times$ higher) and delivers up to 6.7 samples/s per neuron. On TIMIT, \pname{}-max processes 906.3 frames/s per neuron, surpassing ESE's non-spiking LSTM units ($77.1$) by $11.8\times$ and TrueNorth ($0.0033$) by five orders of magnitude. This confirms that the active dendritic tree endows compact ensembles of neurons with disproportionately higher representational and computational density across tasks.
\bem{%Overall, these comparisons 
These results show that integrating active dendritic processing allows \pname{} to achieve competitive accuracy and high throughput with substantially smaller network sizes, while executing in native {\tt FP32} at high dynamic energy efficiency.}

\subsection{Hardware Cost and Scalability}\label{sec:res_resources}
\emph{To assess the hardware cost and scalability of \pname{}}, we report the post-implementation resource utilization of each design we compare on the target AMD Alveo U55C FPGA in \Cref{tab:resources}. Every design with one compute unit uses at most 8\% of the LUTs, 6\% of the DSPs, 10\% of the URAM, and 18\% of the BRAM of the device.
Event-driven processing costs little area. With the same $L = 32$ and the \dmodel{}, \pname{}-1 uses 0.73 to 2.3$\times$ the LUTs of the frame-based accelerator and 1.2 to 3.6$\times$ its DSPs, whereas it processes 18 to 96$\times$ more samples per second (\Cref{sec:res_speed}). It uses more URAM, because each event lane keeps its part of the synapse table in a URAM (\Cref{sec:impl_sharp}), and less BRAM on SHD and SSC. The largest increase is on SHD, whose design point updates $N = 16$ neurons per cycle in the soma, twice as many as on SSC and TIMIT: it uses 581 DSPs, against 282 and 365.
The dendrites also cost less area on \pname{} than on the frame-based accelerator. They raise the LUTs by 1.3 to 1.7$\times$ on \pname{}-1, against 1.6 to 3.3$\times$ on the frame-based accelerator. In \pname{}, an event costs one MAC per neuron in both models (\Cref{sec:dendrites_sharp}), so the dendrites add hardware mainly where the branches are updated.
When scaling to multiple compute units, %To scale, 
\pname{}-max's resources grow in proportion to the units it is equipped with. Even the largest design (\pname{}-max with 5 compute units on TIMIT) uses at most half of any resource. What limits the units is routing: every unit connects to the HBM, which sits next to one SLR, this is why builds with 4 units failed to build on SHD/SSC.
\bem{These results suggest that area does not limit \pname{}: one compute unit uses at most 8\% of the FPGA, and adding units is limited by routing to the memory, not by the resources of the device.}

\definecolor{cFB8D}{HTML}{0072B2}  % blue
\definecolor{cFB32D}{HTML}{56B4E9} % sky
\definecolor{cFB32P}{HTML}{009E73} % green
\definecolor{cS1D}{HTML}{E69F00}   % orange
\definecolor{cS1P}{HTML}{F0E442}   % yellow
\definecolor{cSmax}{HTML}{D55E00}  % vermillion

\pgfplotsset{
  utilbar/.style={
    ybar=0.6pt,
    bar width=2.2pt,
    width=\columnwidth,
    height=3.25cm,
    enlarge x limits=0.14,
    ymin=0,
    symbolic x coords={BRAM,URAM,DSP,FF,LUT},
    xtick=data,
    tick align=inside, tick pos=left,
    ymajorgrids,
    grid style={gray!25,line width=0.3pt},
    axis line style={gray!55,line width=0.5pt},
    major tick length=2pt,
    scaled y ticks=false,
    tick label style={font=\normalsize},
    label style={font=\scriptsize},
    every axis plot/.append style={fill opacity=0.95,draw=black!35,line width=0.25pt},
  }
}

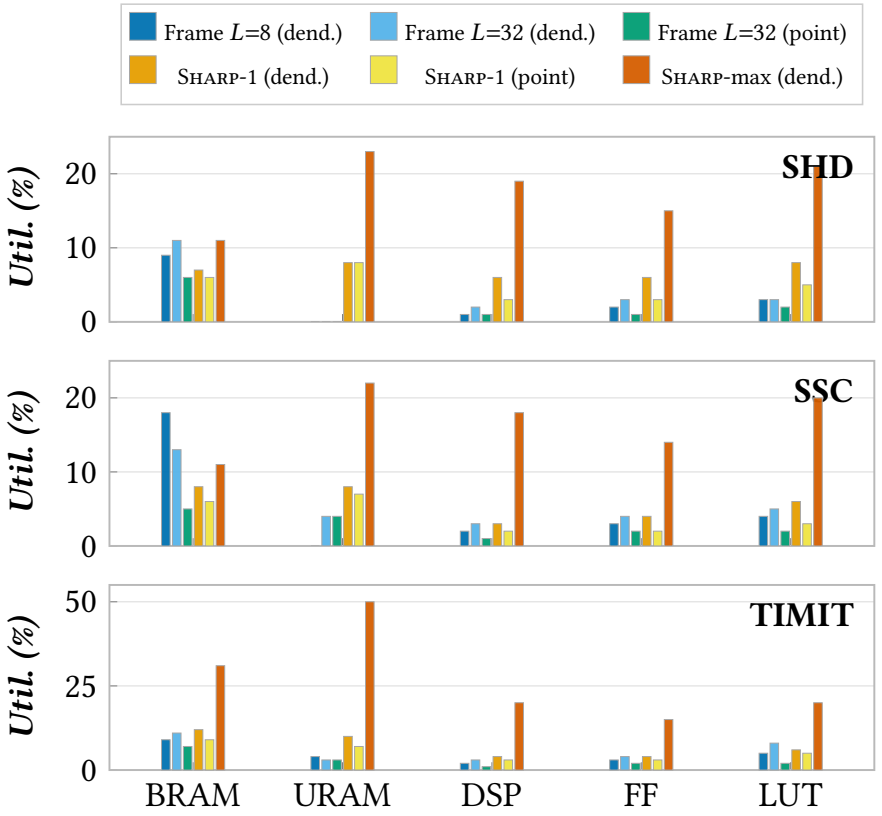
\begin{figure}
\centering
\resizebox{0.7\columnwidth}{!}{
\begin{tikzpicture}
\begin{groupplot}[
  group style={group size=1 by 3, vertical sep=10pt, xticklabels at=edge bottom},
  utilbar,
]

% ---------------- SHD ----------------
\nextgroupplot[ymax=25,ytick={0,10,20},ylabel={\bem{\normalsize Util.\ (\%)}},
  legend style={at={(0.5,1.17)},anchor=south,legend columns=3,
    font=\scriptsize,draw=gray!40,
    /tikz/every even column/.append style={column sep=5pt},
    inner sep=2pt,row sep=0.5pt},
  legend image code/.code={\draw[#1,draw=black!35] (0cm,-0.5mm) rectangle (2.4mm,2mm);},
]
\addplot[fill=cFB8D]  coordinates {(BRAM,9)(URAM,0)(DSP,1)(FF,2)(LUT,3)};
\addplot[fill=cFB32D] coordinates {(BRAM,11)(URAM,0)(DSP,2)(FF,3)(LUT,3)};
\addplot[fill=cFB32P] coordinates {(BRAM,6)(URAM,0)(DSP,1)(FF,1)(LUT,2)};
\addplot[fill=cS1D]   coordinates {(BRAM,7)(URAM,8)(DSP,6)(FF,6)(LUT,8)};
\addplot[fill=cS1P]   coordinates {(BRAM,6)(URAM,8)(DSP,3)(FF,3)(LUT,5)};
\addplot[fill=cSmax]  coordinates {(BRAM,11)(URAM,23)(DSP,19)(FF,15)(LUT,21)};
\legend{Frame $L{=}8$ (dend.),Frame $L{=}32$ (dend.),Frame $L{=}32$ (point),
        \textsc{Sharp}-1 (dend.),\textsc{Sharp}-1 (point),\textsc{Sharp}-max (dend.)}
\node[anchor=north east,font=\normalsize\bfseries] at (rel axis cs:0.99,0.97) {SHD};

% ---------------- SSC ----------------
\nextgroupplot[ymax=25,ytick={0,10,20},ylabel={\bem{\normalsize Util.\ (\%)}}]
\node[anchor=north east,font=\normalsize\bfseries] at (rel axis cs:0.99,0.97) {SSC};
\addplot[fill=cFB8D]  coordinates {(BRAM,18)(URAM,0)(DSP,2)(FF,3)(LUT,4)};
\addplot[fill=cFB32D] coordinates {(BRAM,13)(URAM,4)(DSP,3)(FF,4)(LUT,5)};
\addplot[fill=cFB32P] coordinates {(BRAM,5)(URAM,4)(DSP,1)(FF,2)(LUT,2)};
\addplot[fill=cS1D]   coordinates {(BRAM,8)(URAM,8)(DSP,3)(FF,4)(LUT,6)};
\addplot[fill=cS1P]   coordinates {(BRAM,6)(URAM,7)(DSP,2)(FF,2)(LUT,3)};
\addplot[fill=cSmax]  coordinates {(BRAM,11)(URAM,22)(DSP,18)(FF,14)(LUT,20)};

% ---------------- TIMIT ----------------
\nextgroupplot[ymax=55,ytick={0,25,50},ylabel={\bem{\normalsize Util.\ (\%)}}]
\node[anchor=north east,font=\normalsize\bfseries] at (rel axis cs:0.99,0.97) {TIMIT};
\addplot[fill=cFB8D]  coordinates {(BRAM,9)(URAM,4)(DSP,2)(FF,3)(LUT,5)};
\addplot[fill=cFB32D] coordinates {(BRAM,11)(URAM,3)(DSP,3)(FF,4)(LUT,8)};
\addplot[fill=cFB32P] coordinates {(BRAM,7)(URAM,3)(DSP,1)(FF,2)(LUT,2)};
\addplot[fill=cS1D]   coordinates {(BRAM,12)(URAM,10)(DSP,4)(FF,4)(LUT,6)};
\addplot[fill=cS1P]   coordinates {(BRAM,9)(URAM,7)(DSP,3)(FF,3)(LUT,5)};
\addplot[fill=cSmax]  coordinates {(BRAM,31)(URAM,50)(DSP,20)(FF,15)(LUT,20)};

\end{groupplot}
\end{tikzpicture}
}
\vspace{-3mm}
\caption{FPGA resource utilization %(\% of available device resources)
across the SHD, SSC, and TIMIT workloads. Note the enlarged $y$-axis
range for TIMIT.}
\label{tab:resources}

\end{figure}

\section{Related Work}\label{sec:related_work}

Several works extend the LIF neuron to raise the accuracy of SNNs on temporal
tasks. They add adaptive thresholds~\cite{bellec2018lsnn,yin2021srnn}, learned
time constants~\cite{perez2021heterogeneity}, delays~\cite{hammouamri2024dcls}
or dendritic compartments~\cite{zheng2024dhsnn,chen2026pmsn}. However, these models are mostly evaluated on GPUs. %We equip neurons with dendritic branches with %having 
%conductances to modulate information, %In contrast, %to other work, 
%and on \pname{} each
%input connects to exactly one branch of each neuron. %\textbf{A spike therefore costs
%one MAC per neuron for any number of branches.}

There are many event-driven neuromorphic chips~\cite{akopyan2015truenorth,davies2018loihi,scholze2026spinnaker2}: %such as TrueNorth~\cite{akopyan2015truenorth},
%Loihi~\cite{davies2018loihi} and SpiNNaker2~\cite{scholze2026spinnaker2} are
%event-driven. 
Loihi supports multi-compartment neurons, Loihi~2 supports
programmable neurons~\cite{intel2021loihi2}. %However, their silicon is fixed.
%The network must adapt to the chip. Loihi~2 limits weights to 8
%bits~\cite{intel2021loihi2}. 
However, their fixed arithmetic and memory force the network to be quantized and partitioned. DH-SNN ran on TianjicX without recurrence and
with 8-bit membrane potentials~\cite{zheng2024dhsnn}. In contrast, we
adapt the hardware to the trained network and compute at full {\tt FP32} precision for bit-by-bit matching. %. \pname{} reproduces it bit for bit in FP32.}

Most FPGA accelerators for SNNs use LIF point neurons in fixed-point
arithmetic~\cite{carpegna,szczerek2026quarter,karamimanesh2025survey}. Some
recent research %ones 
add synaptic or axonal delays~\cite{fenn-dma,chen,zhao2025axonal} and multi-compartment design with feedforward network~\cite{chen2026pmsn}.
%The only multi-compartment design we found runs a feedforward network~\cite{chen2026pmsn}. 
%DeltaRNN and Spartus ignore small
%changes of activations while trading accuracy and sparsity~\cite{gao2018deltarnn,gao2022spartus}.
%Event-graph neural networks offer a non-spiking alternative for event-based audio on FPGAs~\cite{jeziorek2026trets}.
Non-spiking FPGA designs also exploit sparse inputs, often approximately~\cite{gao2018deltarnn,gao2022spartus,jeziorek2026trets}.
%Both methods trade accuracy for sparsity. 
\bem{To our knowledge, \pname{} is the first FPGA accelerator for recurrent SNNs with dendritic neurons, and is bit-exact in \texttt{FP32}.} %It skips %only 
%inputs that
%are exactly zero without changing the results.}
%, and skipping them changes no result.}
\section{Limitations}\label{sec:limitations}
\pname{} %currently 
runs recurrent SNNs in {\tt FP32} on a datacenter FPGA. In future, we will extend it to fixed-point arithmetic and edge FPGAs. We will also update the $K$ branches of a neuron in parallel in the soma, to lower the cost of the dendrites.

\noindent {\bf Threats to Validity}. \bem{Internal}: Formal proofs cover the arithmetic of \pname{}, %but its control logic is checked
but we check its control logic only by running the complete test sets. \bem{External}: %Skipping zero products is exact only
%for finite weights and biases other than $-0$. Every model we export meets this,
%but new models must be checked. 
%We evaluate only speech recognition as task. %, and study and networks accelerated on one single FPGA. 
%Expanding tasks and designs would broaden our conclusions. 
 we evaluate only speech recognition, on one FPGA; more
tasks and devices would broaden our conclusions. \bem{Construct}:. %Most of the power of the FPGA card is static. % and does not
%change with the work done.
%Therefore, a faster accelerator uses less energy
%per sample. It saves energy mainly by finishing sooner, not by doing fewer
%operations.
Over 90\% of the Alveo U55C power is the static power of the card, so \pname{} saves energy mainly because it is faster.
\section{Conclusion}\label{sec:conclusion}
We presented \pname{}, a bit-exact, event-driven %FPGA 
accelerator for recurrent
SNNs with dendritic neurons. %It uses up to 19.4$\times$ less energy per sample
%than a GPU at batch 64, and %its dendrites add 
%15.1 accuracy pp on average.
%We will release the code and the formal proofs upon acceptance.
It uses up to 45$\times$ less energy per sample than a compiled GPU, and its dendrites add 15.1 accuracy points on average.

\smallskip

%%%% DO NOT DELETE THE AI DISCLOSURE %%%%

\noindent \bem{AI Disclosure}. Generative AI tools were used for drafting selected text and Tikz-based image codes. Authors revised AI-generated content, accepting full responsibility for the intellectual content.

\clearpage
\newpage

\balance
\bibliographystyle{ACM-Reference-Format}
\bibliography{bib/master,bib/sample-base}

\end{document}